\documentclass[10pt,twocolumn,letterpaper]{article}
\PassOptionsToPackage{capitalize}{cleveref}
\usepackage[pagenumbers]{cvpr}
\usepackage{mathtools,bm,array,multirow,colortbl}
\usepackage{microtype,placeins}
\definecolor{cvprblue}{rgb}{0.21,0.49,0.74}
\definecolor{ours}{HTML}{E9F1FB}
\usepackage[pagebackref,breaklinks,colorlinks,allcolors=cvprblue]{hyperref}
\usepackage{cleveref}
\def\confName{CVPR}
\def\confYear{2027}
\newcommand{\Atime}{A^{\mathrm{time}}}

\title{One Advantage, Many Denoising Steps:\\Credit Assignment in Flow-VLA Reinforcement Learning}
\hypersetup{pdftitle={One Advantage, Many Denoising Steps: Credit Assignment in Flow-VLA Reinforcement Learning},pdfauthor={Lang Qin, Jingwen Li, Xiang Wang, Juan Gabriel Kostelec, Christos Sourmpis, Axel Laborieux, Xiaowen Dong, Qinghai Guo}}
\author{Lang Qin\textsuperscript{1}\quad Jingwen Li\textsuperscript{1}\quad Xiang Wang\textsuperscript{1}\quad Juan Gabriel Kostelec\textsuperscript{2}\\
Christos Sourmpis\textsuperscript{2}\quad Axel Laborieux\textsuperscript{2}\quad Xiaowen Dong\textsuperscript{1}\quad Qinghai Guo\textsuperscript{1}\\[5pt]
\normalsize\textsuperscript{1}Huawei Technologies Ltd., China\qquad \textsuperscript{2}Huawei Technologies Ltd., Switzerland}

\makeatletter
\newcommand{\initPaperLabels}{\let\paperLabel\label\let\caption@xlabel\paperLabel}
\AddToHook{begindocument/end}{\initPaperLabels}
\makeatother
\begin{document}
\maketitle

\begin{abstract}
Flow-based vision-language-action (VLA) policies generate each action chunk
through several stochastic denoising steps, but reinforcement learning
returns only one advantage per chunk. We study how to assign that advantage to the
steps with Denoising-Aware Policy Credit (DAPC), in two variants.
DAPC-Static applies a fixed schedule over the steps. DAPC-Learned derives credit from
a critic on partially denoised actions, trained with a Bellman target along the
denoising chain, an anchor and a monotone refinement term. We show that learned
credit decomposes exactly into an analytic schedule plus two corrections, and that
joint normalization lets even fixed weights change the sign of normalized credit.
On $\pi_0$/LIBERO, Static outperforms single-step PPO with matched data arrival
on Goal and Spatial, and leads it at all eight main checkpoints in each of two
training runs. Learned stays at 98.2--99.0\% over the last 100 updates on Object,
where Static falls to 77.8\%, and finishes best on LIBERO-Long (82.2\% versus 74.6\%).
An Analytic ablation that keeps Learned's analytic schedule and drops its critic leads
Learned on Goal and keeps most of its stability on Object (95.6\% at update 400).
Neither variant wins everywhere: a fixed schedule is already a strong baseline,
and the benefit of learned corrections depends on the task and the budget.
\end{abstract}

\section{Introduction}
\label{sec:intro}

\begin{figure*}[t]
\centering
\includegraphics[width=\linewidth]{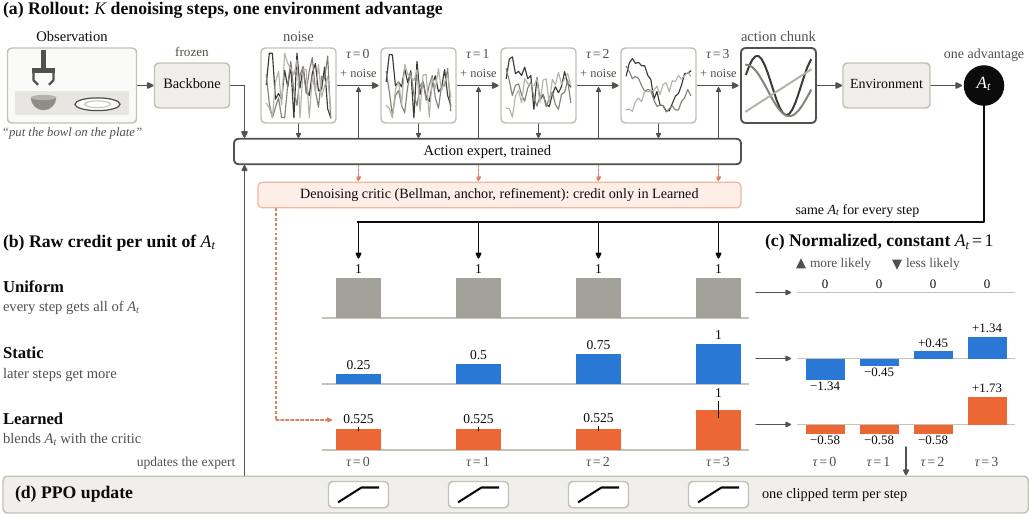}
\caption{\textbf{Splitting one advantage over a denoising chain.}
(a)~A flow VLA refines sampled noise into an action chunk through $K{=}4$
stochastic steps, and the environment returns one advantage $A_t$. The
backbone stays frozen and the action expert is trained; the denoising critic
reads the expert's stop-gradient features and is trained on \Cref{eq:critic}. (b)~Raw credit under each rule
(\Cref{tab:family}). Learned bars show its analytic schedule, and whiskers show
$\pm1$ s.d.\ of the critic remainder (\Cref{eq:decomp}) on six recorded batches,
in units of s.d.$(A)$. (c)~Joint normalization (\Cref{eq:norm}) on a constant
advantage, with Learned reduced to its analytic schedule: Uniform credit
vanishes, and Static credit turns negative on early steps although all its raw
weights are positive. (d)~Each step keeps its own clipped PPO term
(\Cref{eq:family}), and their average updates the action expert. The scene and
trajectories are schematic.}
\label{fig:overview}
\end{figure*}

Vision-language-action (VLA) models map images and instructions to robot
actions and are increasingly built on large pretrained
backbones~\citep{brohan2023rt2,kim2024openvla,octo2024,li2024manipllm,zheng2025uniact,zhao2025cotvla}.
Diffusion and flow-matching action heads~\citep{chi2023diffusion,lipman2023flowmatching}
are a common choice. A flow-matching VLA such as $\pi_0$~\citep{black2024pi0} generates an action
chunk by refining a latent through several denoising steps, yet the
environment rewards only the executed chunk. An online reinforcement learning (RL)
method must therefore choose which steps to score, how to clip their likelihood
ratios, and how to divide one advantage among them, a credit-assignment problem
that also arises in other models where several internal steps serve one
decision~\citep{qin2024attention,qin2025grsn}. The advantage can be
broadcast to every step, reweighted by a fixed schedule as in
DPPO~\citep{ren2024dppo}, or replaced by step-specific credit from a learned
intermediate value as in DIA~\citep{sohal2026dia}. How much a learned critic
adds on top of a good fixed schedule remains an open question.

We treat these choices as instances of Denoising-Aware Policy Credit (DAPC)
and compare two variants on equal footing. DAPC-Static ($W$) scales the
advantage by the late-step schedule $(\tau+1)/K$. DAPC-Learned ($C'$) blends
the advantage with a bootstrapped residual from a denoising critic trained with
anchor and monotone refinement terms. Writing
each rule as a step weight on the advantage plus a remainder relates the two:
the learned rule contains an analytic schedule, $[0.525,0.525,0.525,1]$ for our
hyperparameters, which differs from Static's linear ramp. Raw weights alone do not
settle the comparison, because the joint normalization used in PPO adds
step-dependent offsets to fixed weights, so two rules with similar raw credit can
produce different normalized credit.

A fair comparison must also account for data supply. In an asynchronous
learner, a method with slower updates receives more fresh data per update, so
equal update counts do not mean equal data. We therefore report comparisons at both
matched updates and matched received data, and we add a count-gated PPO control whose
data arrival matches Static's.

Measured this way, Static clearly improves on single-step PPO per update on Goal
and Spatial and leads Learned on Goal. Learned leads Static on LIBERO-Long and is
the most stable method late in training on Object. On Spatial, where performance is
near the ceiling, the two variants differ little. The Analytic ablation, which drops
Learned's critic, leads Learned on Goal and keeps most of its late-training stability on
Object. Because neither variant dominates,
we report both at all checkpoints and do not pick the better one per suite.

Our contributions are:
\begin{itemize}
\item \textbf{An exact decomposition} of learned denoising credit into an
analytic schedule, a baseline gap and a within-chain correction. It yields an
\emph{Analytic} ablation of Learned that uses no critic predictions and so tests whether a
critic adds anything beyond its implied schedule. We also show that joint
normalization turns fixed weights into signed, step-dependent credit (\Cref{sec:method,sec:mechanism}).
\item \textbf{Budget-aware evaluation} of asynchronous flow-VLA RL. Results at
matched updates and at matched received data can disagree: Static's gain over the
Gated control holds under both on Spatial but only per update on Goal
(\Cref{sec:setup,sec:results}).
\item \textbf{A controlled study} of baselines, both variants and their ablations
on $\pi_0$/LIBERO, including complete LIBERO-Long runs and a FlowNoise comparison, from which we derive practical
guidelines for choosing denoising credit (\Cref{sec:results,sec:conclusion}).
\end{itemize}

\section{Related work}
\label{sec:related}

\paragraph{Credit inside a denoising chain.}
DDPO and DPPO formulate policy gradients over denoising steps, and
DPPO applies a fixed denoising discount to a shared
advantage~\citep{black2024ddpo,ren2024dppo}. DPPO also compares
action-conditioned value and $Q$ estimators and finds that the better choice
depends on the task~\citep[Appendix~C.2]{ren2024dppo}. DIA learns values of partially
denoised actions and combines inner and environment advantages for diffusion
robot policies~\citep{sohal2026dia}. Our learned rule differs from DIA in
using a bootstrapped residual instead of within-chain GAE and learned $Q$
targets. Q-Flow learns intermediate values for flows but uses deterministic
value gradients instead of a stochastic PPO surrogate~\citep{doo2026qflow}.
Step-level credit is also studied in image generation.
Diffusion-DPO aligns diffusion models with preferences over whole
trajectories~\citep{wallace2024diffusiondpo}, while SPO and DRM supply
step-aware preferences or dense step-wise rewards~\citep{liang2025spo,zhang2026drm}.
Flow-GRPO and TempFlow-GRPO study per-step clipping and fixed noise-level
weighting~\citep{liu2025flowgrpo,he2026tempflowgrpo}; Stepwise-Flow-GRPO
assigns reward gains of intermediate image estimates to flow
steps~\citep{savani2026stepwise}; and G$^2$RPO confines stochasticity to
single steps to isolate their effect~\citep{zhou2026g2rpo}, much like our
Single-step baseline. Unlike these image-generation methods, our credit comes
from robot environment returns and an action-conditioned critic. Since fixed and
learned denoising credit both exist in prior work, we decompose and compare them.

\paragraph{Online optimization of flow VLAs.}
Online RL now improves VLA policies at scale~\citep{simplevla2025}, and shared
frameworks support it across model families~\citep{rlinfvla2025}. For flow VLAs, $\pi_{\mathrm{RL}}$ introduces
Flow-SDE and Flow-Noise~\citep{chen2025pirl}. Our Single-step baseline is a local
Flow-SDE-style variant, and our FlowNoise baseline is an adaptation on the same base model.
Our ablations also have close prior methods: ReinFlow clips a product of
step ratios~\citep{zhang2025reinflow}, whereas Pooled clips
their geometric mean, and Uniform drops the denoising discount of DPPO.
Other methods change different parts of the pipeline. FPO trains a latent flow
actor around a frozen $\pi_0$ decoder with a flow-matching-loss ratio
proxy~\citep{lyu2025flowpolicyoptimization}. StructRL places structured noise
after a deterministic flow decoder and uses last-step replay~\citep{yang2026structrl},
which affects exploration and the action-space likelihood. SRPO densifies sparse
VLA rewards with progress estimates from successful
trajectories~\citep{fei2026srpo}, and FM-Steer uses a value model on intermediate
flow actions to select candidates at test time~\citep{song2026fmsteer}. We keep
these parts fixed and study how to assign a given advantage to denoising steps.

\paragraph{Step-wise supervision without critics.}
$\pi$-StepNFT runs a full stochastic Flow-SDE chain but optimizes one
uniformly sampled step with terminal-outcome logistic ranking of
mirrored branches instead of a PPO ratio~\citep{wang2026pistepnft}. DLS
shapes sampled denoising steps with privileged digital-twin progress
labels~\citep{chen2026failureboundary}. DiffusionART uses reward-aggregated
velocity guidance for image and video generation~\citep{wan2026diffusionart}.
All our methods train critics, so we do not compare against these critic-free
objectives.

\paragraph{Asynchronous data supply.}
Decoupled actors and learners with off-policy correction go back to
IMPALA~\citep{espeholt2018impala} and are already used in VLA systems such as
RL-VLA$^3$ and AcceRL~\citep{sun2026rlvla3,lu2026accerl}. We use one such
pipeline as is and account for how update times change its data supply.

\section{Credit rules and their structure}
\label{sec:method}

\subsection{A common stochastic surrogate}

For observation $s_t$ (images, state and language), a latent action sequence
is refined over $K$ denoising steps (\Cref{fig:overview}a):
\begin{equation}
\begin{gathered}
x_t^{\tau+1}=\mu_{\theta,\tau}(s_t,x_t^\tau)
                 +\varsigma_\tau\epsilon_\tau,\\
\epsilon_\tau\sim\mathcal N(0,I),\qquad \tau=0,\ldots,K-1.
\end{gathered}
\label{eq:flow}
\end{equation}
The final latent gives the executed action chunk. At evaluation the steps are
deterministic, but the initial latent is still sampled.

The environment signal is the raw generalized advantage estimate (GAE)
$A_t=\Atime_t$~\citep{schulman2016gae}. Its temporal baseline averages a
separate value head along the sampled denoising path,
$B_t=K^{-1}\sum_\tau b_{\mathrm{beh}}(s_t,x_t^\tau,\tau)$, and the return
target is $\widehat G_t=A_t+B_t$ before advantage normalization. Rewards,
baselines and GAE labels stay fixed during the PPO epochs, whereas denoising values
used in actor credit are recomputed at every loss computation and detached; their
own critic loss remains differentiable. \Cref{appendix:implementation} specifies
boundary masks.

Let $\ell_{\theta,\tau}$, $\ell_{p,\tau}$ and $\ell_{b,\tau}$ denote the
current, detached proximal and behavior log-densities on the same scored
coordinates of the saved latent. Omitting numerical guards, the likelihood ratio
and behavior weight are
\begin{equation}
\rho_\tau=e^{\ell_{\theta,\tau}-\ell_{p,\tau}},\qquad
\beta_\tau=e^{\ell_{p,\tau}-\ell_{b,\tau}}.
\end{equation}
With these ratios, the clipped PPO~\citep{schulman2017ppo} objective over the set $\mathcal S$
of scored steps is
\begin{equation}
\mathcal L=-\mathbb E_t\!\left[\frac1{|\mathcal S|}
       \sum_{\tau\in\mathcal S}\beta_\tau q(\rho_\tau,\widetilde c_\tau)\right],
\label{eq:family}
\end{equation}
where $q(r,c)=\min\{rc,\operatorname{clip}(r,1\pm\epsilon)c\}$ and
$\widetilde c_\tau$ is the normalized credit. All methods also use
negative-credit dual clipping and a behavior-weight filter
(\Cref{appendix:implementation}). Pooled and Chain PPO replace the average of
clipped terms with one clipped term on a pooled ratio and behavior weight:
Pooled uses $\bar\rho=\exp(K^{-1}\sum_\tau\log\rho_\tau)$ and similarly
$\bar\beta$, while Chain PPO also includes a shared prior term, giving $K+1$ terms.
Pooling therefore changes PPO clipping, dual clipping and behavior correction
together. \Cref{tab:family} lists all methods and the credit each one uses.

\begin{table*}[t]
\centering\small
\caption{\textbf{Methods compared}: three baselines (top), three ablations
(middle) and the two DAPC variants (bottom, shaded). $A=\Atime_t$ is the stored
environment advantage, $V_\tau$ the action-conditioned denoising critic, and
$a_\tau$ the analytic coefficient in \Cref{eq:decomp}. ``Critic'' marks methods that train the denoising critic; only $C'$ uses its predictions in actor
credit. All methods train a temporal value head. The methods differ in several components at once, so
this is not a factorial design.}
\label{tab:family}
\setlength{\tabcolsep}{5pt}
\begin{tabular}{llllll}
\toprule
Name & Symbol & Scored steps & Ratio and clip & Critic & Raw actor credit \\
\midrule
Single-step & $A'$ & one random & per step & no & $A$ \\
Gated & $A'\text{-dm}$ & one random & per step & no & $A$; gates fresh-data supply \\
Chain PPO & $B$ & all $K$ & pooled, $K+1$ terms & no & $A$ \\
\midrule
Uniform & $U$ & all $K$ & per step & yes & $A$ \\
Pooled & $B^\dagger$ & all $K$ & pooled, $K$ terms & yes & $A$ \\
Analytic & $C_a$ & all $K$ & per step & yes & $a_\tau A$ (Goal, Object) \\
\midrule
\rowcolor{ours}DAPC-Static (ours) & $W$ & all $K$ & per step & yes & $(\tau+1)A/K$ \\
\rowcolor{ours}DAPC-Learned (ours) & $C'$ & all $K$ & per step & yes & $\alpha A+(1-\alpha)(y_\tau-V_\tau)$ \\
\bottomrule
\end{tabular}
\end{table*}

\paragraph{Normalization.}
For methods with a denoising critic (Pooled, Uniform, Analytic and both variants), raw credits are
standardized jointly across valid samples, all $K$ steps and four
learner processes:
\begin{equation}
N(c)_{i,\tau}=\frac{c_{i,\tau}-\mu_{\mathcal M}}
                         {\sigma_{\mathcal M}+10^{-5}}.
\label{eq:norm}
\end{equation}
The statistics use the loss mask $\mathcal M$ before the behavior filter,
so filtered samples still affect them. Methods without this critic
(Single-step, Gated and Chain PPO) standardize $A$ per process and then across processes.

\subsection{Fixed structure and the learned remainder}

Both variants take the form $c_{t,\tau}=w_\tau A_t+r_{t,\tau}$ before
normalization. Static sets $r=0$ and hand-picks $w_\tau=(\tau+1)/K$, a
late-step ramp; $U$ is the special case $w_\tau=1$. Learned instead sets
$c_\tau=\alpha A+(1-\alpha)(y_\tau-V_\tau)$, which blends $A$ with a residual from
a critic $V_\tau$ conditioned on the observation, the noisy action and the
step index. Its bootstrap target is
\begin{equation}
y_\tau=\begin{cases}
\gamma_d V_{\tau+1}+(1-\gamma_d)\widehat G,&\tau<K-1,\\
\widehat G,&\tau=K-1,
\end{cases}
\label{eq:target}
\end{equation}
where targets are detached, $\widehat G=A+B$, and $B$ is the temporal baseline
stored at rollout. The critic minimizes a Huber regression $H$ toward this
$\tau$-Bellman target plus an anchor and a monotone refinement term:
\begin{equation}
\begin{aligned}
\mathcal L_d={}&\frac1K\sum_\tau H(V_\tau-y_\tau)+\lambda_a H(V_0-\widehat B)\\
&+\frac1{K-1}\sum_{\tau<K-1}[V_\tau-V_{\tau+1}+m]_+.
\end{aligned}
\label{eq:critic}
\end{equation}
The anchor ties $V_0$, where the action is still pure noise, to the current
temporal value $\widehat B$, and refinement keeps the value non-decreasing as the
action is denoised. After warmup (\Cref{appendix:implementation}), $\alpha=0.5$,
$\gamma_d=0.95$, $\lambda_a=0.1$ and $m=0.01$. \Cref{sec:ablations} removes each
term to test its role.

\paragraph{Exact decomposition.}
For one sample, let $b=K^{-1}\sum_\tau V_\tau$ and $e_\tau=V_\tau-b$.
Substituting \Cref{eq:target} gives the identity
\begin{equation}
c_\tau=a_\tau A+z^g_\tau+z^e_\tau,
\label{eq:decomp}
\end{equation}
with interior terms
\begin{align}
a_\tau&=\alpha+(1-\alpha)(1-\gamma_d),\nonumber\\
z^g_\tau&=(1-\alpha)(1-\gamma_d)(B-b),\nonumber\\
z^e_\tau&=(1-\alpha)(\gamma_d e_{\tau+1}-e_\tau),
\label{eq:interior}
\end{align}
and terminal terms
\begin{equation}
(a_{K-1},z^g_{K-1},z^e_{K-1})
=\bigl(1,(1-\alpha)(B-b),-(1-\alpha)e_{K-1}\bigr).
\label{eq:terminal}
\end{equation}
Learned credit therefore contains an analytic schedule,
$[0.525,0.525,0.525,1]$ after warmup, which differs from Static's
$[0.25,0.5,0.75,1]$. It also has a baseline-gap term $z^g$, driven by
$B-b$, and a within-chain term $z^e$, driven by step-specific critic
variation. Because $b$
depends on sampled actions, it is not a state-only baseline and $z^g$ need
not vanish, so we treat credit as a heuristic surrogate without an unbiasedness
guarantee. A regression cannot settle the size of this remainder: regressing
credit on $A$ gives slope
$a_\tau+\operatorname{Cov}(A,z^g_\tau+z^e_\tau)/\operatorname{Var}(A)$, so a
slope close to $a_\tau$ does not show that it is negligible. To test what the
remainder adds directly, the Analytic ablation keeps only the analytic part.

\paragraph{Fixed weights change more than the scale.}
When every valid sample contributes all steps, a fixed schedule $w_\tau$
gives $\mu_c=\bar w\mu_A$ and
$\sigma_c^2=\overline{w^2}\sigma_A^2+\operatorname{Var}(w)\mu_A^2$. The
centered numerator of \Cref{eq:norm} is then
\begin{equation}
w_\tau(A_i-\mu_A)+(w_\tau-\bar w)\mu_A.
\label{eq:centering}
\end{equation}
The second term is a step-dependent offset that can flip the sign of credit
even though all weights are positive. For example, with constant $A_i=1$,
$W$ yields approximately $[-1.342,-0.447,0.447,1.342]$ after normalization,
whereas $U$ yields zero (\Cref{fig:overview}c). A fixed schedule can therefore flip the sign of
credit as well as change its scale; the effect on the parameter update also depends
on the score gradients (\Cref{appendix:gradient-identification}).

\section{Experimental protocol}
\label{sec:setup}

\paragraph{Setting.}
All credit and count-control comparisons start from a common supervised
fine-tuned (SFT) $\pi_0$ model on LIBERO-Goal, Spatial and Object~\citep{liu2023libero}. We also compare
Static, Learned and FlowNoise on Long, using a separate SFT model for that suite
(\Cref{appendix:four-suite}) that scores 39.8\% under the same evaluation
protocol (\Cref{tab:long-initial-sft}). Every method uses
$K=4$, execution chunk five, 32 training environments, four
accelerators, global batch 2048, micro-batch 64, two rollout epochs and four
PPO epochs for 400 outer updates. Rewards use chunk-endpoint success.

\paragraph{Evaluation.}
We save checkpoints every 25 updates and use updates $50,100,\ldots,400$ as
the eight main checkpoints, with no best-checkpoint selection. We evaluate each
checkpoint on all ten tasks with 50 fixed reset IDs per task
(500 episodes) using deterministic ODE denoising. The evaluation IDs come from the
training candidate pool, so we measure in-distribution performance and do not test
generalization to held-out initial states.

\paragraph{Update and data budgets.}
The asynchronous learner receives fixed-shape trajectory containers, drops
stale ones, and trains from a store on each process (capacity 14 on Goal and
16 on Spatial/Object), where containers are reused until evicted. We
measure data as received containers. Arrival rates are similar across methods,
but slower updates accumulate more data: by update 400, Static has received
$1.61\times$/$1.48\times$ the containers of Single-step on Goal/Spatial. To
control for this, the Gated method runs single-step PPO but waits for at least $k_w$ never-used
containers per batch, with $k_w$ calibrated on Static in each 50-update window. A
gated run passes if its mean first-use count in every window and its received count at
every main checkpoint lie within $\pm5\%$ of Static's. The primary controls pass on Goal
and Spatial and fail on Object.

\paragraph{Metrics.}
\label{sec:readout}
For a comparison ``$X$ vs.\ $Y$'', the effect at matched updates is the mean of
the differences $X-Y$ at the eight main checkpoints, in percentage points (pp). We call $X$ \emph{leading} when this mean
exceeds 3pp with at least 6/8 positive differences, and \emph{close} when
$|\text{mean}|<2$pp with at least 5/8 differences within $\pm3$pp; otherwise
the comparison is undetermined. We fixed these criteria in advance; they
describe the results and are not significance tests. The same criteria apply at
matched received data, which needs a rule for aligning budgets: rule~(a)
reads $X$ at its latest checkpoint within the budget of $Y$ at each main checkpoint, and
rule~(b) interpolates both methods at eight evenly spaced points of their
common received range. We claim a data-efficiency gain only when both rules
agree. To gauge evaluation noise for fixed policies, we use paired bootstrap
intervals (20,000 task-stratified resamples of the evaluation IDs), whose half-width
is 0.9--1.6pp with 500 episodes per checkpoint. Each comparison changes several
components at once, as \Cref{tab:contrasts} lists.

\paragraph{FlowNoise adaptation.}
Our FlowNoise baseline follows $\pi_{\mathrm{RL}}$~\citep{chen2025pirl}. It
learns step standard deviations with an auxiliary network and scores
the chain with a pooled likelihood, averaging the prior and $K$ step
entries before PPO clipping. It keeps a temporal critic but has no denoising
value head, and it uses an entropy coefficient of 0.005. It shares the base
model, batch and geometry with our methods, which makes it a controlled local
adaptation and not a reproduction of the original training run.
$\pi_{\mathrm{RL}}$ reports 98.2\% on Goal for $\pi_0$ with
Flow-Noise~\citep{chen2025pirl} under its own protocol (64 environments, 8
rollout epochs, 500 epochs). Our shared budget is much smaller (32
environments, 2 rollout epochs, 400 updates) and no method reaches that level
here, so our FlowNoise results describe this budget and do not measure the
method's ceiling. \Cref{appendix:external} details the differences.

\section{Results}
\label{sec:results}

We first ask what fixed structure gains over single-step PPO and what learned
credit adds, then remove components through ablations. \Cref{tab:main-absolute}
gives absolute success for the baselines and both variants, and
\Cref{tab:main-contrasts} summarizes the comparisons other than FlowNoise; rates
at all checkpoints and per-comparison counts and intervals are in
\Cref{appendix:absolute} and \Cref{tab:summary}, and the Object and Long rows of Learned vs.\
Static are detailed in \Cref{appendix:object-pair,appendix:object-long-snapshot}. Among these methods, a DAPC variant is
best in every column except the Object mean, where FlowNoise leads by 1.0pp. Some
ablations score higher on individual suites (\Cref{sec:ablations}).

\begin{table}[t]
\centering\footnotesize\setlength{\tabcolsep}{2.5pt}
\caption{\textbf{Absolute success (\%)} of the baselines and DAPC variants:
mean over the eight main checkpoints / final update 400 (500 episodes per
checkpoint).
\textbf{Bold}: best per column and statistic; \underline{underline}: second
best; shaded: ours. $\ast$:~the Object count gate fails. Dash: not run.
\Cref{tab:ablations} lists the ablations.}
\label{tab:main-absolute}
\begin{tabular}{lcccc}
\toprule
Method & Goal & Spatial & Object & Long \\
\midrule
Single-step & 82.1 / 86.8 & 86.5 / 92.8 & \textemdash & \textemdash \\
Gated & 84.0 / 83.0 & 81.7 / 87.2 & 95.0 / 93.2$^\ast$ & \textemdash \\
Chain PPO & \underline{86.3} / \underline{90.8} & 88.9 / 92.8 & \textemdash & \textemdash \\
FlowNoise & 70.3 / 78.4 & 92.0 / 95.6 & \textbf{97.6} / \underline{97.6} & 50.9 / 41.6 \\
\midrule
\rowcolor{ours}DAPC-Static (ours) & \textbf{88.5} / \textbf{93.2} & \textbf{93.5} / \underline{96.2} & 92.6 / 77.8 & \underline{71.8} / \underline{74.6} \\
\rowcolor{ours}DAPC-Learned (ours) & 84.8 / 88.0 & \underline{92.5} / \textbf{96.4} & \underline{96.6} / \textbf{98.2} & \textbf{75.5} / \textbf{82.2} \\
\bottomrule
\end{tabular}

\end{table}

\begin{table}[t]
\centering\small\setlength{\tabcolsep}{3.5pt}
\caption{\textbf{Comparisons}: mean success difference (pp) over
eight budget points, counted in updates or received data (rules a, b). Positive
values favor the first method. \textbf{Bold}: one method clearly leads;
$\approx$: close; plain: undetermined; gray: descriptive only (count gate
failed). Rule (a) reads the leading method at the other method's budgets; signs
stay first minus second. Rows below the line are ablations.}
\label{tab:main-contrasts}
\begin{tabular}{llrrr}
\toprule
Comparison & Suite & Updates & Recv.\ (a) & Recv.\ (b) \\
\midrule
Static vs. Single-step & Goal & \textbf{+6.40} & +1.20\,$\approx$ & \textbf{+4.03} \\
 & Spatial & \textbf{+7.00} & \textbf{+3.60} & \textbf{+4.45} \\
\addlinespace[2pt]
Static vs. Gated & Goal & \textbf{+4.48} & +2.33 & \textbf{+4.38} \\
 & Spatial & \textbf{+11.85} & \textbf{+10.48} & \textbf{+11.12} \\
 & Object & \textcolor{gray}{$-$2.40} & \textcolor{gray}{$-$1.08} & \textcolor{gray}{+0.28} \\
\addlinespace[2pt]
Learned vs. Static & Goal & \textbf{$-$3.70} & $-$1.50 & \textbf{$-$3.87} \\
 & Spatial & $-$1.05\,$\approx$ & $-$1.05\,$\approx$ & $-$0.82\,$\approx$ \\
 & Object & +3.98 & \textbf{+4.60} & +1.34\,$\approx$ \\
 & Long & \textbf{+3.73} & +2.70 & \textbf{+4.00} \\
\midrule
Static vs. Uniform & Goal & \textbf{+3.05} & +0.90 & \textbf{+3.02} \\
 & Spatial & \textbf{+6.13} & +4.08 & \textbf{+5.14} \\
 & Object & +1.25\,$\approx$ & +0.50 & +1.96 \\
\addlinespace[2pt]
Uniform vs. Pooled & Goal & \textbf{+8.95} & \textbf{+7.35} & \textbf{+8.50} \\
 & Spatial & \textbf{$-$7.30} & \textbf{$-$7.10} & \textbf{$-$6.28} \\
\addlinespace[2pt]
Learned vs. Analytic & Goal & \textbf{$-$3.30} & \textbf{$-$3.30} & \textbf{$-$4.47} \\
 & Object & +0.48\,$\approx$ & $-$2.10 & +0.75\,$\approx$ \\
\bottomrule
\end{tabular}

\end{table}

\subsection{Fixed structure versus single-step PPO}

\begin{figure*}[t]
\centering
\includegraphics[width=\linewidth]{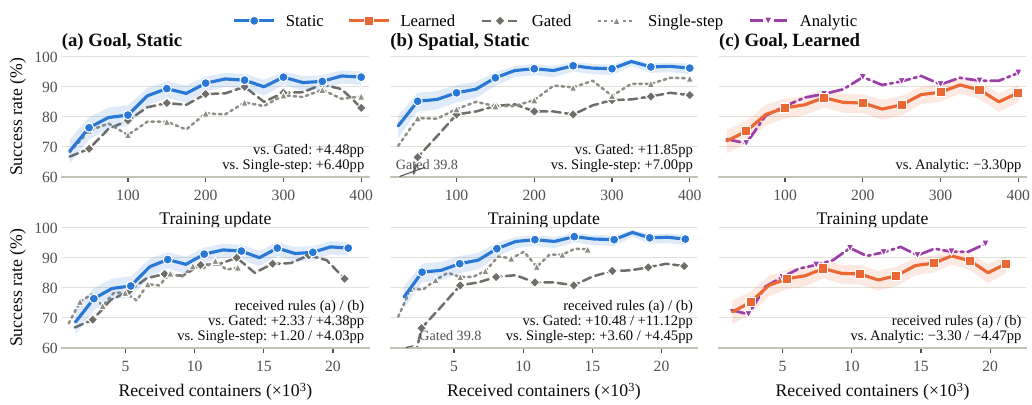}
\caption{\textbf{The same runs on both budget axes:} matched updates (top) and
matched received containers (bottom). Success over 500 episodes at every
checkpoint; markers show the eight main checkpoints and bands show 95\% Wilson
intervals over episodes on the DAPC variants. Printed values are the mean
differences of \Cref{tab:main-contrasts}. Gated's update-25 point on Spatial
(39.8\%) lies below the y-axis range.}
\label{fig:p1prime-p5}
\end{figure*}

\paragraph{Static vs.\ Single-step.}
At matched updates, Static improves on single-step PPO by $+6.40$pp on
Goal and $+7.00$pp on Spatial. Both received-data rules confirm the lead on
Spatial. They disagree on Goal ($+1.20$pp under rule a, $+4.03$pp under rule b),
which suggests that part of the per-update gain comes from Static's larger data
supply and motivates the Gated control.

\paragraph{Static vs.\ Gated.}
With data arrival matched, Static leads Gated by $+4.48$pp on Goal and
$+11.85$pp on Spatial at matched updates, and all eight differences are positive
in both suites (\Cref{fig:p1prime-p5}). On Spatial both received rules agree
($+10.48$/$+11.12$pp), so the gain also holds per unit of received data. On Goal
rule (a) is undetermined ($+2.33$pp), so we can establish the gain only per
update. On Object, Gated fails its count gate, so we treat the $-2.40$pp difference as
descriptive. The gain on Goal and Spatial is broad: 8/10 Goal and 9/10 Spatial tasks
favor Static. One Spatial task contributes $+64$pp, but the other nine still average
$+6.06$pp.

A second training run gives the same direction at matched updates, with all eight
differences positive: $+5.93$pp on Goal (two-run mean $+5.20$pp) and $+5.15$pp on
Spatial (two-run mean $+8.50$pp). Its Gated controls fail the within-run count
check, so these reruns confirm the per-update gain but not count-matched
efficiency (\Cref{tab:goal-p1prime-two-runs,tab:spatial-p1prime-two-runs}).

\subsection{Learned credit and the FlowNoise comparison}

\paragraph{Learned vs.\ Single-step and Static.}
Learned also improves on Single-step ($+2.70$/$+5.95$pp), with a lead only on
Spatial, but it does not improve on Static on Goal or Spatial. The difference from
Static is $-3.70$pp on Goal, a lead for Static, and $-1.05$pp on Spatial (close). The Goal
lead holds per update but not per unit of received data: read at Learned's
data budgets, it is $+1.50$pp under rule (a) and $+3.87$pp under rule (b), so the two
rules disagree. On these two suites, Learned shows no measurable gain
over the fixed schedule.

\paragraph{Static and Learned vs.\ FlowNoise.}
\Cref{appendix:external-complete} compares both variants with FlowNoise
(\Cref{fig:external-primary}). On Goal, both
outperform FlowNoise, whose eight-checkpoint mean at this budget is 70.3\%.
Static and Learned lead by $+14.74$ and $+11.42$pp under rule
(b), by $+14.48$/$+11.63$pp under rule (a) and by $+18.23$/$+14.53$pp at matched
updates. On Spatial, both comparisons are close under rule (b)
($-0.33$/$-1.07$pp), and Static's difference changes sign at matched updates
($+1.50$pp). Final success there is 95.6--96.4\% for all three methods, near the
ceiling, and opposing task effects cancel in the suite mean
(\Cref{appendix:external-tasks}).

\begin{figure*}[t]
\centering
\includegraphics[width=\linewidth]{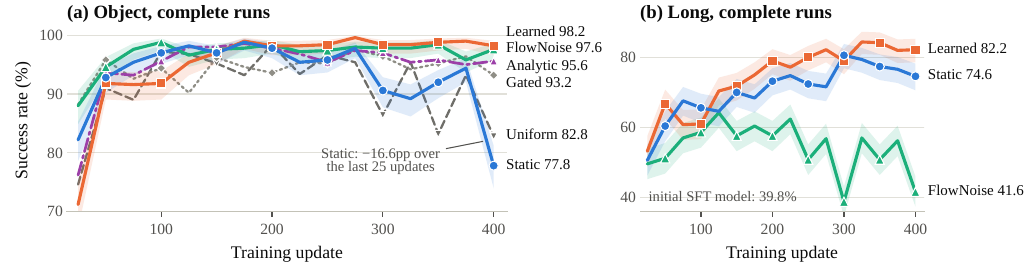}
\caption{\textbf{Learning curves on Object and Long.} Success over 500
episodes at every checkpoint, labeled at the last one. Markers show the main
checkpoints and bands show 95\% Wilson intervals over episodes. (a)~Complete
Object runs, with Analytic in purple and Uniform and Gated in gray; Gated failed its count gate here
and is descriptive only. (b)~Complete Long runs, from the Long-specific SFT model.}
\label{fig:object-long-profiles}
\end{figure*}

\paragraph{Object.}
Static loses ground late in training, while Learned stays near the ceiling
(\Cref{fig:object-long-profiles} and \Cref{tab:main-absolute}). Over updates
300--400, Learned averages 98.6\% (98.2--99.0\%) and Static 88.8\%, which ends at
77.8\% (\Cref{appendix:object-pair}). A second Static run, with received data within
5\% of Learned's, reproduces the decline (87.3\% over updates 300--400).
Over the whole curve the gap is smaller: $+3.98$pp at matched updates (5/8 main
checkpoints positive), $+4.60$pp under rule (a) and $+1.34$pp under rule (b).
On Object, Learned's advantage is late-training stability, and its Analytic schedule
alone keeps most of it (95.8\% over updates 300--400; Learned vs.\ Analytic is
$+0.48$pp at matched updates, close).

\paragraph{Long.}
With its dedicated SFT model, Long has complete runs for all three methods
(\Cref{tab:long-early-snapshot,fig:object-long-profiles}). Both variants lead
FlowNoise at matched updates, under rule (a) and under rule (b): Static by
$+20.90$/$+19.65$/$+18.87$pp and Learned by $+24.63$/$+22.93$/$+21.48$pp, with all
eight differences positive in each. Learned also leads Static by $+3.73$pp at
matched updates and $+4.00$pp under rule (b), while rule (a) gives $+2.70$pp, and
it ends at 82.2\% against 74.6\% for Static and 41.6\% for FlowNoise. An exploratory
RoboCasa observation beyond LIBERO is in \Cref{appendix:robocasa}.

\begin{figure*}[t]
\centering
\includegraphics[width=\linewidth]{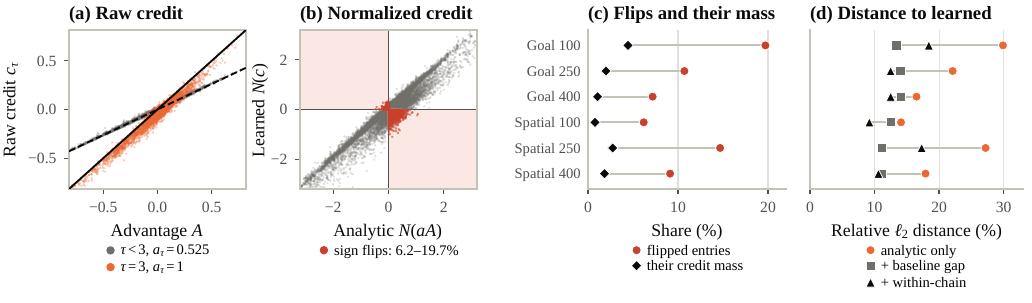}
\caption{\textbf{Normalized credit differs from its analytic substitute} on
six recorded Learned batches. (a)~Raw credit follows the analytic coefficients
(black lines). (b)~After normalization, entries in the shaded quadrants change
sign under analytic replacement; they sit near zero. (c)~Fraction of entries
that flip per batch, and their share of learned absolute credit mass.
(d)~Relative distance from learned credit of the analytic substitute and of
the analytic substitute plus either remainder, each re-normalized per loss
computation.}
\label{fig:remainder}
\end{figure*}

\subsection{Ablations}
\label{sec:ablations}

\begin{table}[t]
\centering\footnotesize\setlength{\tabcolsep}{3pt}
\caption{\textbf{Ablations.} (a)~Mean over the eight
main checkpoints / final update 400; some pairs also differ in code path
(\Cref{appendix:implementation}). (b)~Success at update 499 over 1000 episodes,
with batch size 80 (\Cref{appendix:critic-loss-ablation}); each difference has an
evaluation standard error of about 1.9pp. Values in (a) and (b) are not comparable.}
\label{tab:ablations}
\begin{tabular}{lccc}
\toprule
(a) Setup of Sec.~\ref{sec:setup} & Goal & Spatial & Object \\
\midrule
DAPC-Static & 88.5 / 93.2 & 93.5 / 96.2 & 92.6 / 77.8 \\
\quad Uniform: w/o schedule & 85.5 / 83.0 & 87.4 / 85.0 & 91.4 / 82.8 \\
\quad Pooled: Uniform + pooled ratio & 76.5 / 74.0 & 94.7 / 98.0 & \textemdash \\
\midrule
DAPC-Learned & 84.8 / 88.0 & 92.5 / 96.4 & 96.6 / 98.2 \\
\quad Analytic: w/o remainder & 88.1 / 94.6 & \textemdash & 96.1 / 95.6 \\
\bottomrule
\end{tabular}

\smallskip

\begin{tabular}{lcc}
\toprule
(b) Earlier small-batch study, Spatial & Success (\%) & vs.\ Learned (pp) \\
\midrule
Learned, earlier implementation & 79.6 &  \\
\quad w/o monotone refinement & 74.9 & $-$4.7 \\
\quad w/o $\tau$-Bellman bootstrap & 76.7 & $-$2.9 \\
\quad w/o anchor & 80.9 & $+$1.3 \\
PPO-SDE & 66.6 & $-$13.0 \\
\bottomrule
\end{tabular}

\end{table}

\Cref{tab:ablations} removes components from the two variants. Part~(a) uses our
main setup, and part~(b) comes from an earlier small-batch study with its own
reference run.

\paragraph{Late-step schedule.}
Static's schedule improves on uniform broadcasting by $+3.05$pp on Goal and
$+6.13$pp on Spatial at matched updates. Rule (a) is undetermined on both suites,
however, and these pairs also differ in training code path. On Object,
where both share the code path, the difference is $+1.25$pp (close), and Static ends
5pp lower. The schedule helps on Goal and Spatial per update.

\paragraph{Per-step clipping.}
Pooling the ratios of Uniform gives Pooled. Uniform beats Pooled on Goal
($+8.95$pp) and loses to it on Spatial ($-7.30$pp), and both received-data rules keep
these directions. The Goal mean is driven by a few tasks (median task effect
$-1.00$pp, 4/10 tasks positive), whereas Pooled wins at all eight checkpoints on
Spatial. Pooled exceeds both DAPC variants on Spatial yet is one of the two
weakest methods on Goal, so neither ablation is better across suites
(\Cref{fig:p2-cross-suite}). Because the two differ in ratio pooling, dual clipping
and behavior correction at once, we cannot attribute this reversal to clipping alone.

\paragraph{Critic remainder.}
Replacing the learned remainder with its analytic schedule does not hurt on Goal and
costs little on Object.
Learned vs.\ Analytic is $-3.30$pp, a lead for Analytic that also holds under both
received-data rules. Analytic is ahead at seven of eight main checkpoints
(\Cref{fig:p1prime-p5}), although the ten-task median is $+0.63$pp. Analytic
leads with 5.67--7.45\% fewer received containers, and the fixed schedules of Static
and Analytic take the top two places on Goal in both statistics. On Object, Learned
stays 1.40--3.00pp ahead of Analytic at the last four main checkpoints.

\paragraph{Critic loss.}
The earlier study disables each term of \Cref{eq:critic} in turn. Removing monotone
refinement costs $-4.7$pp, removing the $\tau$-Bellman bootstrap costs $-2.9$pp,
and removing the anchor changes little ($+1.3$pp, within evaluation noise). For
reference, a PPO-SDE run without the denoising critic stays at the initial level at
this batch size (66.6\% vs.\ 66.8\%). The bootstrap result fits our decomposition:
with $\gamma_d=0$, every $a_\tau$ in \Cref{eq:decomp} equals one, so the late-step
schedule disappears. Anchor and refinement shape only the critic and therefore act
through the remainder. These runs differ from part~(a) in suite and scale, so we
offer one hypothesis: the remainder is worth keeping only when its critic is well
constrained.

\section{Mechanism: raw versus normalized credit}
\label{sec:mechanism}

If learned credit were essentially its analytic schedule, the remainder
could be dropped. We test this on recorded batches: one Learned batch at Goal
and Spatial checkpoints 100, 250 and 400, each comprising eight loss computations
across four processes.

Raw credit looks close to analytic (\Cref{fig:remainder}a). Fitted slopes on $A$ are
close to $[0.52,0.52,0.52,1]$, a linear fit leaves only 0.1--2.9\% of credit
variance unexplained, and the critic's cross-step spread is only
0.083--0.125 of its cross-sample spread. After normalization, however, the
analytic substitute differs from learned credit by 14--30\% relative
$\ell_2$, and Static credit differs by 30--40\%.

To locate this difference, we use the exact split in \Cref{eq:decomp} and
compare $N(c)$ with $N(aA)$, $N(aA+z^g)$ and $N(aA+z^e)$, re-normalizing each
substitute on its original group of loss computations. Analytic replacement flips the
sign of 6.2--19.7\% of valid entries (one per sample and step), although these entries
carry only 0.78--4.44\% of the learned absolute credit mass
(\Cref{fig:remainder} and \Cref{tab:credit-remainder}). The critic remainder thus
flips the sign of up to a fifth of the entries, mostly those near zero, an
effect that a simple rescaling could not produce. These credit-level differences
do not bound the policy-gradient change (\Cref{appendix:gradient-identification}). Because Analytic keeps the schedule and drops
only this remainder, it is a useful ablation for any denoising critic.

\section{Limitations}
\label{sec:limitations}

Our study uses one architecture ($\pi_0$), $K=4$, one chunk size and one
asynchronous platform. It evaluates single-arm LIBERO suites, leaves bimanual
benchmarks such as RoboTwin~\citep{mu2025robotwin} to future work, and stops
training at 400 updates. Long uses a separate SFT model.
Within this scope, methods differ in several components and in data supply, which
limits causal attribution, and received containers do not equal environment
interactions or matched data age.

\section{Conclusion}
\label{sec:conclusion}

We studied how flow-VLA reinforcement learning should assign one
environment advantage to denoising steps. Learned credit decomposes
exactly into an analytic schedule plus critic corrections that are small in raw
scale, and joint
normalization lets even fixed schedules change the sign of normalized credit. In
our experiments the two variants have different strengths, and conclusions can
change depending on whether budgets are counted in updates or in received data.
From these results we suggest four guidelines. (i)~Start from fixed credit that weights the
final step most: Static gave the most consistent gains over single-step PPO, and the Analytic
schedule $[0.525,0.525,0.525,1]$ matches Static on Goal and holds 95--97\% late on Object;
neither uses critic predictions. (ii)~Compare
any learned critic with its Analytic schedule, which isolates what the critic
adds. (iii)~In asynchronous training, report results at both matched updates and
matched data. (iv)~Consider learned credit for long-horizon tasks and for peak late-training
accuracy: on Long it leads Static by $+3.73$pp at matched updates and ends at 82.2\% versus
74.6\%, and on Object it adds 1.40--3.00pp over Analytic at the last four main
checkpoints.
\label{sec:conclusion-end}

{\small
\bibliographystyle{ieeenat_fullname}
\bibliography{references,references_extra}
}
\onecolumn
\begin{center}\Large\bfseries Supplementary Material\end{center}
\appendix
\let\originalsection\section
\renewcommand{\section}{\FloatBarrier\originalsection}
\renewcommand{\topfraction}{.92}\renewcommand{\bottomfraction}{.85}
\renewcommand{\textfraction}{.08}\renewcommand{\floatpagefraction}{.85}
\setcounter{topnumber}{4}\setcounter{bottomnumber}{3}\setcounter{totalnumber}{6}
\setlength{\textfloatsep}{9pt plus 2pt minus 2pt}
\setlength{\floatsep}{7pt plus 2pt minus 2pt}
\setlength{\intextsep}{7pt plus 2pt minus 2pt}
\setcounter{table}{0}\renewcommand{\theHtable}{supp.\arabic{table}}\renewcommand{\thetable}{S\arabic{table}}
\setcounter{figure}{0}\renewcommand{\theHfigure}{supp.\arabic{figure}}\renewcommand{\thefigure}{S\arabic{figure}}
\setcounter{equation}{0}\renewcommand{\theHequation}{supp.\arabic{equation}}\renewcommand{\theequation}{S\arabic{equation}}
\paragraph{Notation.}
The main text names methods; this supplement also uses their symbols
(\Cref{tab:family}): Single-step $A'$, Gated $A'\text{-dm}$, Chain PPO
$B$, FlowNoise (FN), Static $W$, Learned $C'$, and the ablations Uniform
$U$, Pooled $B^\dagger$ and Analytic $C_a$. We label the comparisons P1 (Static
vs.\ Single-step), P1$'$ (Static vs.\ Gated), P2 (Uniform vs.\ Pooled),
P3 (Static vs.\ Uniform), P4 (Learned vs.\ Static) and P5 (Learned vs.\
Analytic). Results come from one training run per method (seed 0), and Static and
Gated also have a second run on Goal and Spatial; their two complete runs differ by
1.45pp and 6.70pp on the two suites. Static also has a second Object run
(\Cref{appendix:object-pair}), $-0.17$pp from the first at matched updates.
Intervals describe evaluation noise for fixed policies.

\section{Exact decomposition and joint normalization}
\label{appendix:algebra}

\paragraph{Proof of the decomposition.}
For a fixed saved sample, substituting $V_\tau=b+e_\tau$ and
$\widehat G=A+B$ gives, at an interior step,
\begin{align}
y_\tau-V_\tau
&=\gamma_d(b+e_{\tau+1})+(1-\gamma_d)(A+B)-(b+e_\tau)\\
&=(1-\gamma_d)A+(1-\gamma_d)(B-b)+\gamma_d e_{\tau+1}-e_\tau.
\end{align}
At the terminal step the residual is $A+(B-b)-e_{K-1}$. Multiplying both
residuals by $1-\alpha$ and adding $\alpha A$ yields
\Cref{eq:decomp,eq:interior,eq:terminal}. The identity holds for any
critic, accurate or not. For $\operatorname{Var}(A)>0$, the OLS slope of
credit on $A$ is
\[
\frac{\operatorname{Cov}(A,c_\tau)}{\operatorname{Var}(A)}
=a_\tau+\frac{\operatorname{Cov}(A,z^g_\tau+z^e_\tau)}{\operatorname{Var}(A)},
\]
so a slope close to $a_\tau$ does not imply that the remainders vanish.

Three baseline quantities are easy to confuse. $B$ is the stored
rollout-time temporal prediction; $b$ averages the current denoising critic
on a saved chain; and the current temporal-head prediction anchors the
critic loss. The first two can depend on noisy actions. Our diagnostics
reconstruct $B=\widehat G-A$, not the anchor.

\paragraph{Normalizing fixed weights.}
When a mask is shared across all $K$ steps, every valid sample is paired
with every fixed weight, so $\mathbb E[wA]=\bar w\mu_A$ and
$\mathbb E[(wA)^2]=\overline{w^2}(\sigma_A^2+\mu_A^2)$. Hence
\[
\sigma_c^2=\overline{w^2}\sigma_A^2+
               (\overline{w^2}-\bar w^2)\mu_A^2,
\qquad
N(wA)_{i,\tau}=
\frac{w_\tau(A_i-\mu_A)+(w_\tau-\bar w)\mu_A}
{\sqrt{\overline{w^2}\sigma_A^2+\operatorname{Var}(w)\mu_A^2}+10^{-5}}.
\]
Standardizing each step separately would cancel positive fixed weights up
to the numerical epsilon; the deployed loss standardizes jointly, which is
what produces the step-dependent offset. The constant-advantage example in
the main text shows that sign changes are possible; it does not measure
how often they occur in training.

\subsection{Credit values do not identify a parameter gradient}
\label{appendix:gradient-identification}

Consider the local actor loss with detached credits, all $nK$ entries valid,
behavior weights and ratios equal to one, and clipping inactive. With
$J_{i,\tau}=\nabla_\theta\ell_{\theta,i,\tau}$,
\begin{equation}
\nabla_\theta\mathcal L_{\rm actor}
=-\frac1{nK}\sum_{i,\tau}N(c)_{i,\tau}J_{i,\tau}.
\label{eq:credit-gradient-projection}
\end{equation}
The gradient is a projection of the credit tensor onto the policy Jacobian,
so credits alone do not determine it. This holds for the local actor term;
the critic gradient, optimizer state and norm clipping are separate.

For the common-step mask, with $\epsilon_N=10^{-5}$,
\begin{equation}
\begin{gathered}
N(wA)_{i,\tau}=s_\tau N(A)_i+d_\tau,\\
s_\tau=\frac{w_\tau(\sigma_A+\epsilon_N)}{\sigma_{wA}+\epsilon_N},\qquad
d_\tau=\frac{(w_\tau-\bar w)\mu_A}{\sigma_{wA}+\epsilon_N}.
\end{gathered}
\end{equation}
The centering offset contributes
$-(nK)^{-1}\sum_\tau d_\tau\sum_iJ_{i,\tau}$ to the gradient, which cancels
when the empirical score sum vanishes at every step. A nonzero offset
therefore does not by itself imply a nonzero gradient contribution, and
clipped, filtered, off-policy losses additionally require their realized
weights and active sets.

\paragraph{Counterexample.}
Take $n=2$, $K=4$, $A_i=1$, $w_\tau=(\tau+1)/4$, $h_\tau=w_\tau-\bar w$, and
the scalar Gaussian policy $p_\theta(x\mid\tau)=\mathcal N(x;\theta h_\tau,1)$,
evaluated at $\theta=0$ with matching saved and proximal policies. In one
batch, $x_{1,\tau}=1$ and $x_{2,\tau}=-1$; in another both equal $1$. Both
batches have identical $N(U)=0$, $N(W)=h_\tau/(\sigma_w+\epsilon_N)$ and
log-score loss gradients, but $J_{i,\tau}=x_{i,\tau}h_\tau$ differs: the
balanced batch gives a zero gradient and the aligned batch
$-\sigma_w^2/(\sigma_w+\epsilon_N)$. Running our loss kernel on CPU with
float32 inputs reproduces these values (\Cref{tab:constructed-gradient-limits}).

\begin{table}[h]
\centering\small
\caption{Constructed scalar-Gaussian checks (not VLA training data). Credits
and log-score gradients are identical across the two rows; only the policy
Jacobians differ.}
\label{tab:constructed-gradient-limits}
\begin{tabular}{lrrr}
\toprule
Stored pair & $\|N(W)-N(U)\|_2$ & $\partial_\theta\mathcal L_U$ & $\partial_\theta\mathcal L_W$ \\
\midrule
$(+1,-1)$ & 2.828326 & 0.000000 & 0.000000 \\
$(+1,+1)$ & 2.828326 & 0.000000 & -0.279498 \\
\bottomrule
\end{tabular}

\end{table}

\section{Implementation details}
\label{appendix:implementation}

\paragraph{Environment advantage.}
Let $t$ index executed action chunks, $R_t$ the chunk reward and $B_t$ the
stored temporal-head prediction averaged over the $K$ noisy-action states.
The GAE recursion is
\begin{align}
\delta_t &= R_t+\gamma q_t B_{t+1}-B_t,\\
A_t &= \delta_t+\gamma\lambda m_t A_{t+1},
\qquad \widehat G_t=A_t+B_t,
\label{eq:gae-labels}
\end{align}
with zero continuation beyond the rollout end and its stored final bootstrap
value. The mask $m_t$ stops the trace at any episode boundary, whereas $q_t$
controls bootstrapping: it excludes true terminations but permits bootstrap
at truncation, falling back to the done flag when termination flags are
absent. The chunk reward sums the five relative-success increments,
$R_t=\sum_{j=1}^{5}(z_{t,j}-z_{t,j-1})=z_{t,5}-z_{t,0}$, without trimming by
the physical loss mask. The target is therefore not a Monte-Carlo
ever-success label.

\paragraph{Gradient stops.}
We write $\operatorname{sg}$ for stop-gradient. GAE labels and stored
values are not differentiated. For $C'$, $y_\tau$ uses stop-gradient
next-step values and actor credit is
$\alpha A+(1-\alpha)(y_\tau-\operatorname{sg}V_\tau)$. The current $V_\tau$
is recomputed at each loss call and is not frozen across PPO epochs, and
its regression, anchor and refinement losses keep their gradients. The
anchor reference is the detached current temporal prediction, not the
stored $B_t$. Features entering both critics are detached, although
model-wide gradient clipping still couples critic and actor updates.

\paragraph{Scoring.}
The model evolves a $50\times32$ latent sequence, while the policy score
sums Gaussian log-densities over the first five action positions and seven
environment coordinates, conditioned on the full saved latent. Rollout
storage and actor recomputation use the same slice. $A'$ selects one
step uniformly per rollout forward call, shared across the call's
batch; its other steps are deterministic.

\paragraph{Asynchronous correction.}
The proximal reference is detached. Where exact recomputation is not used,
it interpolates log-densities as $\ell_p=(1-\eta)\ell_b+\eta\ell_\theta$ with
$\eta=\operatorname{clip}((v_\theta-1-v_b)/(v_\theta-v_b),0,1)$, so a
one-version-old sample uses $\eta=0$ and a sample at gap $d$ uses $1-1/d$.
Policy and behavior log-ratio differences are clamped to $[-20,20]$ before
exponentiation. Negative-credit dual clipping uses coefficient 3, and actor
samples whose mean behavior weight exceeds 5 are masked after
normalization. $B^\dagger$ applies ratio and dual clipping once to the
$K$-term geometric mean and pools its behavior weight the same way; $B$
also includes the shared initial-prior term, with denominator $K+1$. We do
not prove convergence or unbiasedness for these composite estimators. Logged
ratio, KL and clip metrics are not comparable between pooled and per-step
objectives.

For per-step methods with a denoising critic, write $c=N(c^{\rm raw})$ and let
$M_i$ be the original sample mask. The local actor term is
\begin{align}
D(r,c)&=\begin{cases}\max\{q(r,c),3c\},&c<0,\\q(r,c),&c\ge0,\end{cases}\\
h_i&=\mathbf1\!\left[K^{-1}\sum_\tau\beta_{i,\tau}\le5\right],\\
\mathcal L_{\rm actor}
&=-\frac{\sum_i M_i h_i K^{-1}\sum_\tau
                  \beta_{i,\tau}D(\rho_{i,\tau},c_{i,\tau})}
              {\max(1,\sum_i M_i h_i)}
\label{eq:implemented-actor}
\end{align}
per kernel call, before trainer accumulation. Credits are normalized with
$M$ before applying $h$, so filtered samples still enter normalization and
value losses. The denominator counts accepted samples, not their importance
weights. $B^\dagger$ pools policy and behavior log-ratios in its actor term
but keeps the same filter, computed from the arithmetic mean of the
per-step behavior weights. $B$ and FN use their own
pooled score and behavior weight.

\paragraph{Critic architecture.}
An action expert supplies a stop-gradient mean-pooled suffix feature
$h_{t,\tau}\in\mathbb R^{1024}$, already conditioned on noisy actions and
time. A learned 32-dimensional step embedding is concatenated before a
three-hidden-layer ReLU MLP with widths $1056\to512\to256\to128\to1$:
$V_\tau=\phi([\operatorname{sg}(h_{t,\tau});e_\tau])$. No additional action
embedding or FiLM branch is used. The temporal head is a
$1024\to512\to256\to128\to1$ ReLU MLP. Neither head uses normalization or
dropout. Hidden weights use Kaiming-normal fan-out initialization; final
weights and step embeddings use a normal distribution with standard
deviation 0.02; biases start at zero.

\paragraph{Critic objective.}
The denoising critic minimizes
\begin{align}
\mathcal L_d={}&\frac1K\sum_\tau H_{10}(V_\tau-\operatorname{sg}(y_\tau))
+0.1H_{10}(V_0-\operatorname{sg}(\widehat B^{\mathrm{cur}}))\\
&+\frac1{K-1}\sum_{\tau<K-1}[V_\tau-V_{\tau+1}+0.01]_+,
\end{align}
where $H_{10}$ is the Huber loss with $\delta=10$ and
$\widehat B^{\mathrm{cur}}$ averages the current temporal head on the saved
chain; the outer coefficient is 0.5. The temporal head is separate from
$V_\tau$ and supplies rollout GAE in every method. $U$, $W$, $C_a$ and
$B^\dagger$ also train this denoising critic, although only $C'$ uses it in
actor credit. Because model-wide norm clipping (limit 1) can rescale policy
gradients through the value-head gradients, removing critic training
would not necessarily leave the policy update unchanged.

\paragraph{Hyperparameters.}
Actor and value-head learning rates are $5\times10^{-6}$ and $10^{-4}$; the
step embedding uses the actor rate. AdamW uses $(0.9,0.95)$,
$\epsilon=10^{-8}$ and weight decay 0.01. The PPO clip width is 0.2, value
clip 0.2, discount 0.99 and GAE $\lambda=0.95$. We fixed these settings in
advance and did not tune them on the evaluation results. The learned blend warms up for
15 updates and anneals over 35 updates to $\alpha=0.5$, and the denoising
discount reaches 0.95 after 50 updates. For the version index $n$ passed to
the loss,
\begin{align}
\alpha(n)&=1-\tfrac12\operatorname{clip}((n-15)/35,0,1),\\
\gamma_d(n)&=0.95\operatorname{clip}(n/50,0,1).
\label{eq:credit-warmup}
\end{align}
Here $n$ is the learner's policy version, while the proximal-reference argument is
$v_\theta=n+1$; neither counts Adam calls or PPO epochs. The Analytic ablation
$C_a$ follows the same schedules, with
$a_\tau(n)=\alpha(n)+(1-\alpha(n))(1-\gamma_d(n))$ inside the chain and
$a_{K-1}=1$. $U$ and $B^\dagger$ set the blend to one, and $W$ uses its fixed
schedule.

\paragraph{Update sequence.}
Each outer update fixes a store batch and computes GAE labels from its
stored rewards and values. In each of four PPO epochs, every loss call
recomputes current log-probabilities and both value heads on the saved
chains, builds scheduled targets and detached actor credit, normalizes
credit across four ranks, and applies proximal ratios, behavior weighting,
filtering and PPO/dual clipping. Value losses use the original mask; only
the actor uses the filtered mask. Gradients accumulate to the global batch,
are norm-clipped jointly, and update the model with AdamW.

\paragraph{Code paths.}
In the primary runs, the Goal/Spatial methods $A'$, $W$ and $C'$ share the baseline
implementation; $A'\text{-dm}$ adds the count gate; $U$ uses the accelerated
implementation; $B^\dagger$ is accelerated with pooling; and Goal $C_a$ is
accelerated with analytic credit. Object $C_a$ uses the Object $C'$ code path with
analytic credit. Object $U$ and $W$ both use the
accelerated path, and the $B$ runs use shared-KV attention on the PPO
path. Fixed-input four-rank checks over two AdamW updates confirm numerical
agreement between paths, but asynchronous data arrival still differs.
Evaluation uses eager attention on both paths.

\begin{table}[htbp]
\centering\small
\caption{What each comparison changes. Supply denotes first-used data per
update. ``Accelerated'' names a training implementation.}
\label{tab:contrasts}
\begin{tabular}{lp{6.1cm}p{6.4cm}}
\toprule
Comparison & Changes & Identification limit \\
\midrule
P1 $W-A'$ & scored set, denoising critic, credit, normalization, supply & no single component or supply effect isolated \\
P1$'$ $W-A'\text{-dm}$ & P1 ingredients plus a count gate & count match, when it passes, does not match age/reuse \\
P2 $U-B^\dagger$ & ratio/PPO/dual-clip aggregation and behavior correction & not clipping location alone or finer credit \\
P3 $W-U$ & weights before joint normalization; Goal/Spatial cross paths & not weighting isolated from supply and code path \\
P4 $C'-W$ & learned and fixed credits of different shapes & not the learned remainder alone \\
P5 $C'-C_a$ & learned versus analytic credit; crosses paths & no isolated remainder effect or component attribution \\
\bottomrule
\end{tabular}
\end{table}

\section{FlowNoise adaptation}
\label{appendix:external}

\paragraph{Method.}
The FN baseline uses the FlowNoise implementation of the training framework,
which is separate from its Flow-SDE branch. It learns a diagonal noise scale for each step from
action-expert suffix features and uses the ODE Euler mean, whereas $W$ and
$C'$ use the fixed-noise SDE mean and scale. All three score every
step but aggregate scores and assign credit differently
(\Cref{tab:external-identity}), so the comparison changes several
ingredients together. $A'$ remains our single-step Flow-SDE-style control.

\begin{table}[htbp]
\centering\small
\caption{Differences between the methods in the FlowNoise comparison. $N$ is the joint
loss-call standardization; FN standardizes $A$ like the methods without a denoising critic.}
\label{tab:external-identity}
\begin{tabular}{lp{4.4cm}p{4.1cm}p{4.1cm}}
\toprule
Property & FN adaptation & Static $W$ & Learned $C'$ \\
\midrule
Step mean & ODE Euler & fixed-noise SDE & fixed-noise SDE \\
Noise scale & learned from suffix features & prescribed by SDE schedule & prescribed by SDE schedule \\
Stochastic / scored set & all $K$ & all $K$ & all $K$ \\
Ratio and clip & pooled; prior plus $K$ entries & per step & per step \\
Actor credit & environment advantage $A$ & $N((\tau+1)A/K)$ & $N(\alpha A+(1-\alpha)(y_\tau-V_\tau))$ \\
Temporal value head & trained & trained & trained \\
Denoising value head & absent & trained, not used in actor credit & trained and used in actor credit \\
Entropy coefficient & 0.005 & 0 & 0 \\
\bottomrule
\end{tabular}
\end{table}

\paragraph{Noise parameterization.}
The noise MLP has widths $1024\to128\to64\to32$ with tanh hidden
activations and takes suffix-token features. Let $g$ be its raw output.
The noise range $(s_{\min},s_{\max})=(0.08,0.16)$ bounds the
standard deviation: the implementation stores $L_{\min}=\log(s_{\min}^2)$ and
$L_{\max}=\log(s_{\max}^2)$ and computes
\[
\sigma(g)=\exp\!\left(\frac12\left[
L_{\min}+(L_{\max}-L_{\min})\frac{\tanh g+1}{2}\right]\right),
\]
so standard deviations lie between the two endpoints. The entropy coefficient is 0.005. At evaluation, ODE sampling
bypasses the noise head, while the initial latent is still sampled.

\paragraph{Pooled chain score.}
The reference defines a joint chain likelihood with learned-noise
steps~\citep[Sec.~4.1, Eqs.~4--5]{chen2025pirl}. Our implementation
keeps the executed five-by-seven coordinate slice and averages the
initial-prior and $K$ step entries. For a fixed shared prior, the
policy ratio (numerical guards omitted) is
\[
\rho_{\mathrm{FN}}
=\exp\!\left(\frac1{K+1}\sum_{\tau=0}^{K-1}
       [\ell_{\theta,\tau}-\ell_{p,\tau}]\right),
\]
and the behavior correction is pooled analogously before one PPO/dual
clip. The difference from a summed chain ratio matters under clipping: at
$K=4$, per-step log-ratio differences of 0.1 give a chain-sum ratio of
$e^{0.4}\approx1.492$ but a pooled ratio of $e^{0.08}\approx1.083$, and only
the former exceeds the 1.2 clip boundary for positive credit. No
learning-rate rescaling makes the two clipped objectives identical for every
sample. We keep the framework's mean-pooled form as implemented, without
choosing between sum and mean based on results.

\paragraph{Shared conditions.}
FN uses the same SFT and normalization assets, $K=4$, latent horizon 50,
execution chunk five and seven scored coordinates as our methods. These SFT assets
carry one caveat: the historical controls did not record SFT checksums, and our SFT
asset is not guaranteed to be byte-identical to the reference authors'. The
Goal/Spatial runs use 32 environments, two rollout epochs, four PPO epochs,
global batch 2048, micro-batch 64, actor/environment seeds 42/0 and
horizon/store pairs 320/14 and 240/16. Learning rates are $5\times10^{-6}$
(actor) and $10^{-4}$ (value), with discount 0.99, GAE 0.95, clip width 0.2,
dual clip 3 and behavior threshold 5. Each run starts from SFT, trains to
outer version 400 and saves every 25 versions. These shared settings do not
equalize environment interactions, data age or compute.
\Cref{tab:external-protocol} contrasts them with the reference protocol.

\begin{table}[htbp]
\centering\small
\caption{Reference protocol versus our adaptation. Reference entries are for
$\pi_0$ on Goal/Spatial~\citep[Appendix~B.2 and Table~11]{chen2025pirl}.
Reference epochs and our outer updates are different units.}
\label{tab:external-protocol}
\begin{tabular}{p{3.4cm}p{6.1cm}p{6.1cm}}
\toprule
Condition & Reference & Local FN adaptation \\
\midrule
Parallel environments / rollout epochs & 64 / 8 & 32 / 2 \\
Training upper limit & 500 named epochs & 400 outer policy updates \\
Hardware / execution & eight H100; co-located serial execution & four accelerators; asynchronous actor--learner \\
Batch / PPO epochs & 2048 / 4 & 2048 / 4 \\
Goal / Spatial horizon & 320 / 240 & 320 / 240 \\
Latent / executed horizon; $K$ & 50 / 5; 4 & 50 / 5; 4 \\
\bottomrule
\end{tabular}
\end{table}

\paragraph{Implementation path.}
FN uses an optimized training path (cached-prefix preprocessing, micro-batch
prefetching and deferred bookkeeping), while the reused $W/C'$ runs keep
their original paths. The optimizations leave the environment interaction,
model, step kernels, objectives and checkpointing unchanged, but they
can alter asynchronous arrival timing, so we make no wall-clock claims.
Early FN runs superseded during implementation are excluded from all results;
\Cref{tab:flownoise-early} reports their training success.

\paragraph{Tuning.}
We did not use the evaluation results to choose FN's noise range, learning
rate, seed, suite or checkpoint. The credit methods did have a longer development
history, however. Our results therefore rank the methods in our setting and say
nothing about how FlowNoise performs in its original setting.

\paragraph{Four-suite design and Long initialization.}
\label{appendix:four-suite}
The FlowNoise comparison covers $W$, $C'$ and FN on all four suites (twelve
method--suite cells), with $W-\mathrm{FN}$ and $C'-\mathrm{FN}$ as the two primary
comparisons and $C'-W$ reported alongside them. We reuse the
existing Goal/Spatial $W,C'$ and Object $W$ runs and add five new runs:
Object $C'$/FN and Long $W/C'$/FN. Every run targets 400 outer updates
and evaluation at all sixteen checkpoints on ten tasks with fifty fixed
reset IDs. We never fill a missing cell with a published score or a better
checkpoint.

Goal, Spatial and Object use a shared SFT model. Long uses the dedicated
LIBERO-Long SFT model at the preselected revision \texttt{cc392caf}, shared
by all three Long methods.\footnote{The public asset is
\texttt{RLinf-Pi0-LIBERO-Long-SFT}, pinned to revision
\texttt{cc392caf163f715c55f21d9e60a1ea0c88e2e443}.} Initialization is
therefore shared within each suite but not across suites.

\paragraph{Long protocol.}
Long uses horizon 520 for training, rollout and evaluation, chosen before any results to fit the chunk-five and batch geometry; Object uses
240. The reference uses 480 steps and a replan horizon of 10 on
Long~\citep[Table~11]{chen2025pirl}, so our Long scores are not directly
comparable to its results. Other settings match the remaining suites: global/micro-batch
2048/64, 32 environments, two rollout epochs, four PPO epochs and store
capacity 16. Because a longer horizon changes the work per outer update,
received containers are compared only within a suite. The newer Object
$C'$ and Long FN/$C'$ runs use additional start-up optimizations; fixed-input
checks confirmed that they leave actions, physics, observations, rewards and
random-number state unchanged.

\paragraph{Initial Long performance.}
The Long SFT model achieves 199 successes in 500 episodes (39.8\%;
\Cref{tab:long-initial-sft}) under our $K=4$, chunk-five, horizon-520
protocol. We use this only as a pre-RL reference. It is not meant to reproduce
the published SFT score and is not part of the training curves.

\begin{table}[htbp]
\centering\small\setlength{\tabcolsep}{4pt}
\caption{Initial Long SFT model with $K=4$, execution chunk five and evaluation horizon 520: successes out of 50 per task. This single initial policy is not part of the training curves.}
\label{tab:long-initial-sft}
\begin{tabular}{lrrrrrrrrrrr}
\toprule
Task ID & 0 & 1 & 2 & 3 & 4 & 5 & 6 & 7 & 8 & 9 & All ten \\
\midrule
Successes & 8 & 43 & 37 & 35 & 13 & 29 & 8 & 18 & 4 & 4 & 199/500 (39.8\%) \\
\bottomrule
\end{tabular}
\end{table}

\paragraph{Evaluation.}
Evaluation passes \texttt{mode=eval} to the action model, which selects ODE
updates at every denoising step with no added noise. The initial
Gaussian latent is still sampled, so the rollout is deterministic only given
that latent; we did not fix common latent draws across methods.

\section{Absolute success at every checkpoint}
\label{appendix:absolute}

The following tables report every checkpoint of the completed
method/suite series summarized in \Cref{tab:absolute}; Object Learned is in \Cref{appendix:object-pair}. Each rate is the
success count over 500 episodes. Means use only the eight main checkpoints
and keep full precision until the comparisons in \Cref{tab:summary} are
rounded. We select no checkpoint. The second
runs of the Goal and Spatial count control appear separately below, and
exploratory runs are left out.

Object's count-gated control passes its first-use windows and gate records but
fails five cumulative-received checks, so its rows are descriptive. We keep the late drops in Object $W/U$ and Goal $U/B^\dagger$ and
have not identified their cause.

\begin{table}[htbp]
\centering\small\setlength{\tabcolsep}{3pt}
\caption{LIBERO-Goal: all sixteen 500-episode success rates (\%). Means use only updates 50,100,$\ldots$,400.}
\label{tab:absolute-full16-goal}
\begin{tabular}{lrrrrrrrrrrrrrrrr}
\toprule
Method & 25 & 50 & 75 & 100 & 125 & 150 & 175 & 200 & 225 & 250 & 275 & 300 & 325 & 350 & 375 & 400 \\
\midrule
$A'$ & 68.2 & 75.4 & 77.8 & 74.0 & 78.4 & 78.4 & 75.8 & 81.2 & 80.8 & 84.8 & 83.6 & 87.2 & 86.6 & 89.0 & 86.0 & 86.8 \\
$A'\text{-dm}$ & 66.8 & 69.4 & 76.0 & 78.8 & 83.2 & 84.6 & 84.0 & 87.6 & 87.8 & 90.0 & 85.0 & 88.0 & 88.2 & 90.8 & 89.2 & 83.0 \\
$B$ & 59.2 & 73.4 & 77.2 & 81.4 & 85.2 & 88.0 & 90.2 & 90.2 & 87.4 & 89.0 & 88.0 & 88.8 & 91.0 & 88.6 & 87.6 & 90.8 \\
$B^\dagger$ & 56.0 & 62.6 & 67.8 & 74.2 & 74.4 & 73.8 & 80.6 & 75.2 & 76.4 & 85.0 & 83.6 & 82.8 & 83.8 & 84.4 & 75.8 & 74.0 \\
$U$ & 68.6 & 75.2 & 80.2 & 81.8 & 84.0 & 89.6 & 91.2 & 88.4 & 90.4 & 89.2 & 89.0 & 91.4 & 83.0 & 85.0 & 84.4 & 83.0 \\
$W$ & 68.6 & 76.4 & 79.8 & 80.6 & 87.0 & 89.4 & 87.8 & 91.2 & 92.6 & 92.2 & 90.0 & 93.2 & 91.4 & 91.8 & 93.6 & 93.2 \\
$C'$ & 72.0 & 75.2 & 80.8 & 83.0 & 84.0 & 86.4 & 84.8 & 84.6 & 82.6 & 84.0 & 87.4 & 88.2 & 90.6 & 89.0 & 85.0 & 88.0 \\
$C_a$ & 72.6 & 71.2 & 80.4 & 83.6 & 86.4 & 87.6 & 89.2 & 93.2 & 90.6 & 91.8 & 93.6 & 90.8 & 93.0 & 92.0 & 92.0 & 94.6 \\
\bottomrule
\end{tabular}
\end{table}

\begin{table}[htbp]
\centering\small\setlength{\tabcolsep}{3pt}
\caption{LIBERO-Spatial: all sixteen 500-episode success rates (\%). Means use only updates 50,100,$\ldots$,400.}
\label{tab:absolute-full16-spatial}
\begin{tabular}{lrrrrrrrrrrrrrrrr}
\toprule
Method & 25 & 50 & 75 & 100 & 125 & 150 & 175 & 200 & 225 & 250 & 275 & 300 & 325 & 350 & 375 & 400 \\
\midrule
$A'$ & 70.4 & 79.6 & 79.4 & 82.6 & 85.0 & 83.6 & 83.6 & 85.6 & 90.4 & 89.8 & 92.0 & 87.0 & 91.0 & 91.0 & 93.0 & 92.8 \\
$A'\text{-dm}$ & 39.8 & 66.6 & 73.6 & 80.8 & 81.8 & 83.6 & 84.2 & 81.8 & 81.8 & 80.8 & 83.8 & 85.6 & 85.8 & 86.8 & 88.0 & 87.2 \\
$B$ & 78.0 & 81.4 & 83.4 & 84.0 & 85.2 & 83.2 & 87.6 & 92.8 & 91.8 & 92.2 & 93.6 & 91.2 & 94.0 & 93.8 & 92.2 & 92.8 \\
$B^\dagger$ & 79.6 & 90.4 & 91.6 & 92.0 & 92.2 & 91.6 & 93.2 & 95.4 & 95.6 & 96.2 & 97.2 & 96.4 & 97.6 & 97.4 & 98.4 & 98.0 \\
$U$ & 78.6 & 82.6 & 88.8 & 88.0 & 90.8 & 89.2 & 94.4 & 94.2 & 92.0 & 89.0 & 92.6 & 85.0 & 86.4 & 86.0 & 89.0 & 85.0 \\
$W$ & 77.0 & 85.2 & 85.8 & 88.0 & 89.2 & 93.0 & 95.4 & 96.0 & 95.4 & 97.0 & 96.2 & 96.0 & 98.4 & 96.6 & 96.8 & 96.2 \\
$C'$ & 70.2 & 82.0 & 85.6 & 88.4 & 89.8 & 91.0 & 91.4 & 93.0 & 95.6 & 96.2 & 96.2 & 96.6 & 94.8 & 96.0 & 97.0 & 96.4 \\
\bottomrule
\end{tabular}
\end{table}

\begin{table}[htbp]
\centering\small\setlength{\tabcolsep}{3pt}
\caption{LIBERO-Object: all sixteen 500-episode success rates (\%). Means use only updates 50,100,$\ldots$,400.}
\label{tab:absolute-full16-object}
\begin{tabular}{lrrrrrrrrrrrrrrrr}
\toprule
Method & 25 & 50 & 75 & 100 & 125 & 150 & 175 & 200 & 225 & 250 & 275 & 300 & 325 & 350 & 375 & 400 \\
\midrule
$A'\text{-dm}$ & 88.2 & 95.8 & 92.6 & 94.4 & 90.2 & 96.2 & 94.6 & 93.6 & 95.4 & 95.2 & 97.6 & 96.4 & 94.2 & 95.2 & 96.4 & 93.2 \\
$U$ & 74.6 & 91.0 & 89.0 & 97.2 & 96.8 & 95.2 & 93.2 & 98.4 & 93.4 & 96.6 & 95.4 & 86.4 & 95.4 & 83.2 & 93.2 & 82.8 \\
$W$ & 82.2 & 92.8 & 95.4 & 97.0 & 98.2 & 97.0 & 98.8 & 97.8 & 95.4 & 95.8 & 97.8 & 90.6 & 89.2 & 92.0 & 94.4 & 77.8 \\
$C_a$ & 76.2 & 93.6 & 93.2 & 95.6 & 98.0 & 98.0 & 98.6 & 97.8 & 96.8 & 95.4 & 97.4 & 97.0 & 95.4 & 95.8 & 95.0 & 95.6 \\
\bottomrule
\end{tabular}
\end{table}

\section{Detailed comparison results}

\Cref{tab:summary} expands main-text \Cref{tab:main-contrasts} with the
counts behind each label and the evaluation-ID intervals. The main-text
\Cref{tab:main-absolute} rounds to one decimal; \Cref{tab:absolute} keeps
three decimals so that the rounded differences can be reconstructed exactly.

\begin{table}[htbp]
\centering
\caption{All comparisons (pp). Parentheses give (positive
points; points within $\pm3$pp) out of eight, followed by the label: the
leading method's symbol, CB (close), UD (undetermined) or D (descriptive
only, count gate failed). Eval.\ CI: paired 95\% interval over evaluation
IDs at matched updates, computed for the Goal and Spatial rows. P4/P5 show forward labels only; main-text \Cref{tab:main-contrasts} tests both directions.}
\label{tab:summary}
\small\setlength{\tabcolsep}{3pt}
\begin{tabular}{llllll}
\toprule
Comparison & Suite & Updates & Eval.\ CI & Recv (a) & Recv (b) \\
\midrule
P1 $W-A'$ & Goal & $+6.40$ (8; 2) $W$ & $[4.85, 7.98]$ & $+1.20$ (6; 5) CB & $+4.03$ (8; 3) $W$ \\
 & Spatial & $+7.00$ (8; 0) $W$ & $[5.95, 8.08]$ & $+3.60$ (7; 2) $W$ & $+4.45$ (8; 1) $W$ \\
P1$'$ $W-A'\text{-dm}$ & Goal & $+4.48$ (8; 3) $W$ & $[3.08, 5.88]$ & $+2.33$ (7; 7) UD & $+4.38$ (8; 2) $W$ \\
 & Spatial & $+11.85$ (8; 0) $W$ & $[10.83, 12.90]$ & $+10.48$ (8; 0) $W$ & $+11.12$ (8; 0) $W$ \\
 & Object & $-2.40$ D (unmatched) & $[-3.62, -1.18]$ & $-1.08$ D & $+0.28$ D \\
P2 $U-B^\dagger$ & Goal & $+8.95$ (8; 1) $U$ & $[7.50, 10.42]$ & $+7.35$ (7; 1) $U$ & $+8.50$ (8; 1) $U$ \\
 & Spatial & $-7.30$ (0; 2) $B^\dagger$ & $[-8.53, -6.08]$ & $-7.10$ (0; 2) $B^\dagger$ & $-6.28$ (0; 3) $B^\dagger$ \\
P3 $W-U$ & Goal & $+3.05$ (6; 6) $W$ & $[1.62, 4.50]$ & $+0.90$ (3; 4) UD & $+3.02$ (6; 5) $W$ \\
 & Spatial & $+6.13$ (7; 3) $W$ & $[4.97, 7.28]$ & $+4.08$ (5; 3) UD & $+5.14$ (6; 4) $W$ \\
 & Object & $+1.25$ (4; 5) CB & $[0.23, 2.27]$ & $+0.50$ (4; 4) UD & $+1.96$ (6; 4) UD \\
P4 $C'-W$ & Goal & $-3.70$ (1; 4) UD & $[-4.98, -2.43]$ & $-4.08$ (1; 4) UD & $-3.87$ (1; 2) UD \\
 & Spatial & $-1.05$ (3; 7) CB & $[-1.93, -0.17]$ & $-1.05$ (3; 7) CB & $-0.82$ (2; 8) CB \\
 & Object & $+3.98$ (5; 4) UD & \textemdash & $+4.60$ (6; 5) $C'$ & $+1.34$ (6; 7) CB \\
 & Long & $+3.73$ (6; 2) $C'$ & \textemdash & $+2.70$ (6; 1) UD & $+4.00$ (7; 1) $C'$ \\
P5 $C'-C_a$ & Goal & $-3.30$ (1; 4) UD & $[-4.53, -2.05]$ & $-4.50$ (1; 2) UD & $-4.47$ (0; 4) UD \\
 & Object & $+0.48$ (5; 7) CB & \textemdash & $-2.10$ (5; 6) UD & $+0.75$ (5; 6) CB \\
\bottomrule
\end{tabular}

\end{table}

\begin{table}[htbp]
\centering\small\setlength{\tabcolsep}{3pt}
\caption{Absolute success (\%) of completed runs: mean of the eight
main checkpoints / final update 400. Three decimals allow exact
reconstruction of the rounded comparisons. Each checkpoint uses 500 episodes.
Dash: not part of the design. $\ast$: the Object count gate fails, so these
rates are descriptive. FN is reported in \Cref{appendix:external-complete}.}
\label{tab:absolute}
\begin{tabular}{lrrr}
\toprule
Method & Goal & Spatial & Object \\
\midrule
$A'$ & 82.100 / 86.8 & 86.500 / 92.8 & \textemdash \\
$A'\text{-dm}$ & 84.025 / 83.0 & 81.650 / 87.2 & 95.000 / 93.2$^\ast$ \\
$B$ & 86.275 / 90.8 & 88.925 / 92.8 & \textemdash \\
$B^\dagger$ & 76.500 / 74.0 & 94.675 / 98.0 & \textemdash \\
$U$ & 85.450 / 83.0 & 87.375 / 85.0 & 91.350 / 82.8 \\
$W$ & 88.500 / 93.2 & 93.500 / 96.2 & 92.600 / 77.8 \\
$C'$ & 84.800 / 88.0 & 92.450 / 96.4 & 96.575 / 98.2 \\
$C_a$ & 88.100 / 94.6 & \textemdash & \textemdash \\
\bottomrule
\end{tabular}

\end{table}

\section{Goal count-control comparison across two training runs}
\label{appendix:goal-p1prime-two-runs}

Both Goal runs complete 400 updates and sixteen 500-episode evaluations per method.
Here $A_s$ denotes $A'\text{-dm}$ in training run $s$.
All eight differences at the main checkpoints are positive in both runs, with
exact means $+4.475$ and $+5.925$pp (two-run mean $+5.200$pp; half-difference
$0.725$pp). Both runs pass all eight first-use and received-count checks against
the prespecified calibration $W_0$, as well as the full four-rank gate audit, so
the two-run rule at matched updates is satisfied.
Run 1 does not pass its additional within-run count check against $W_1$:
the step-50 received deviation is $-7.12\%$ and window-three first use
differs by $+5.050505\ldots\%$. Later passes do not make up for either failure.
In window three, the gate's minimum mean 13 exceeds the same-run tolerance
ceiling $1.05\times12.375=12.99375$, so that gate cannot meet the within-run
five-percent band in this window.
As a result, neither run establishes sample efficiency on Goal: run 0 fails one
received-data rule, and run 1 fails the within-run count check even though
both received-data rules favor $W_1$. This comparison involves Static and the
gated single-step method and does not involve $C'$. The $W_0/W_1$ training
code paths differ. Conditional intervals resample evaluation IDs at fixed policies.
We infer nothing here about Spatial or P2--P4.

\begin{table}[htbp]
\centering\footnotesize
\caption{Goal $W-A^\prime$-dm in pp. $\ast$: calibrated to $W_0$ only, with no within-run count match. Intervals come from resampling evaluation IDs at fixed policies and do not capture training-run uncertainty.}
\label{tab:goal-p1prime-two-runs}
\begin{tabular}{rrrrrrr}
\toprule
Run & $\Delta_{\rm upd}$ & 95\% eval-ID CI & $\Delta_{\rm recv(a)}$ & $\Delta_{\rm recv(b)}$ & Check $W_0$ & Check $W_1$ \\
\midrule
0 & +4.48 & $[3.08,5.88]$ & +2.33 & +4.38 & yes & -- \\
1 & +5.93$^\ast$ & $[4.47,7.33]$ & +4.18$^\ast$ & +5.26$^\ast$ & yes & no \\
\bottomrule
\end{tabular}
\end{table}

\begin{figure}[htbp]
\centering
\includegraphics[width=0.74\linewidth]{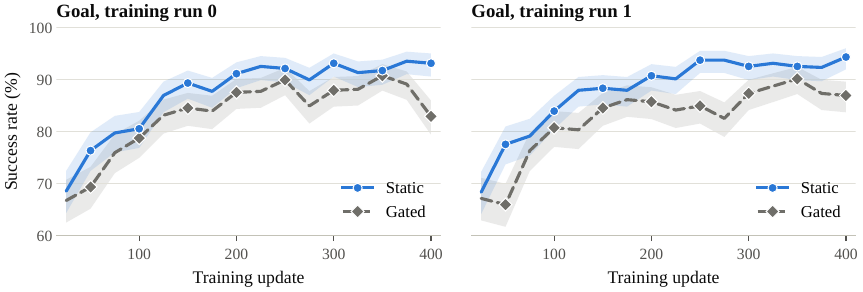}
\caption{Goal count-control curves for both complete training runs, with
identical axis limits across panels. Each point is a 500-episode success rate.
Markers show the eight main checkpoints and bands show 95\% Wilson intervals over episodes. The curves compare methods at
matched updates and do not show matched-age or within-run sample efficiency.}
\label{fig:goal-p1prime-two-runs}
\end{figure}

\begin{table}[htbp]
\centering\footnotesize\setlength{\tabcolsep}{3pt}
\begin{minipage}[t]{0.49\linewidth}\centering
\caption{Goal success rates (\%) at all sixteen checkpoints and $W-A_s$ differences (pp). Means use updates $50,100,\ldots,400$ only.}
\paperLabel{tab:goal-p1prime-two-runs-checkpoints}
\begin{tabular}{rrrrrrr}
\toprule
Update & $W_0$ & $A_0$ & $W_1$ & $A_1$ & $\Delta_0$ & $\Delta_1$ \\
\midrule
25 & 68.60 & 66.80 & 68.40 & 67.20 & +1.80 & +1.20 \\
50 & 76.40 & 69.40 & 77.60 & 66.00 & +7.00 & +11.60 \\
75 & 79.80 & 76.00 & 79.20 & 76.40 & +3.80 & +2.80 \\
100 & 80.60 & 78.80 & 84.00 & 80.80 & +1.80 & +3.20 \\
125 & 87.00 & 83.20 & 88.00 & 80.40 & +3.80 & +7.60 \\
150 & 89.40 & 84.60 & 88.40 & 84.60 & +4.80 & +3.80 \\
175 & 87.80 & 84.00 & 88.00 & 86.20 & +3.80 & +1.80 \\
200 & 91.20 & 87.60 & 90.80 & 85.80 & +3.60 & +5.00 \\
225 & 92.60 & 87.80 & 90.20 & 84.20 & +4.80 & +6.00 \\
250 & 92.20 & 90.00 & 93.80 & 85.00 & +2.20 & +8.80 \\
275 & 90.00 & 85.00 & 93.80 & 82.60 & +5.00 & +11.20 \\
300 & 93.20 & 88.00 & 92.60 & 87.40 & +5.20 & +5.20 \\
325 & 91.40 & 88.20 & 93.20 & 88.80 & +3.20 & +4.40 \\
350 & 91.80 & 90.80 & 92.60 & 90.20 & +1.00 & +2.40 \\
375 & 93.60 & 89.20 & 92.40 & 87.40 & +4.40 & +5.00 \\
400 & 93.20 & 83.00 & 94.40 & 87.00 & +10.20 & +7.40 \\
\bottomrule
\end{tabular}
\end{minipage}\hfill
\begin{minipage}[t]{0.49\linewidth}\centering
\caption{All ten Goal tasks: mean success (\%) over the eight main checkpoints and $W-A_s$ differences (pp).}
\paperLabel{tab:goal-p1prime-two-runs-tasks}
\begin{tabular}{rrrrrrr}
\toprule
Task ID & $W_0$ & $A_0$ & $W_1$ & $A_1$ & $\Delta_0$ & $\Delta_1$ \\
\midrule
0 & 77.75 & 72.00 & 72.50 & 73.75 & +5.75 & -1.25 \\
1 & 98.50 & 98.00 & 99.00 & 96.75 & +0.50 & +2.25 \\
2 & 89.00 & 83.50 & 89.50 & 75.00 & +5.50 & +14.50 \\
3 & 85.75 & 73.50 & 84.75 & 86.00 & +12.25 & -1.25 \\
4 & 83.50 & 77.00 & 85.00 & 81.00 & +6.50 & +4.00 \\
5 & 96.75 & 97.50 & 100.00 & 91.50 & -0.75 & +8.50 \\
6 & 89.00 & 85.25 & 90.75 & 82.25 & +3.75 & +8.50 \\
7 & 97.00 & 99.50 & 99.75 & 98.75 & -2.50 & +1.00 \\
8 & 99.50 & 98.00 & 99.50 & 99.00 & +1.50 & +0.50 \\
9 & 68.25 & 56.00 & 72.00 & 49.50 & +12.25 & +22.50 \\
\bottomrule
\end{tabular}
\end{minipage}
\end{table}

The count-match and uncertainty caveats of
\Cref{tab:goal-p1prime-two-runs} also apply to the checkpoint and task breakdowns
in \Cref{tab:goal-p1prime-two-runs-checkpoints,tab:goal-p1prime-two-runs-tasks}.

\section{Spatial count-control comparison across two training runs}
\label{appendix:spatial-p1prime-two-runs}

Both Spatial pairs complete 400 updates and all sixteen 500-episode
evaluations per method. The exact eight-policy mean differences are
$+11.85$ and $+5.15$pp, both 8/8 positive. Their two-run mean is $+8.50$pp with
half-difference 3.35pp, which is descriptive and is not a population interval.
Run 1 ends at 95.8\% for $W$ and 94.6\% for gated PPO.

Both runs pass their prespecified calibration to $W_0$, including the
four-rank gate audit. Run 1 fails its additional within-run check against
$W_1$: seven first-use windows (2--8) and seven received counts at the main
checkpoints (100--400) exceed the five-percent band. The first-use deviations are
5.01--14.10\%, and the failing received deviations are 7.62--10.80\%.
The rule at matched updates is satisfied, but the $+5.13$/$+5.34$pp received
readings do not restore within-run count matching. The two $W$ runs also
differ in training path. The comparison involves Static and the gated single-step method and does not
involve $C'$.

\begin{table}[htbp]
\centering\footnotesize
\caption{Spatial P1$'$: $W-A^\prime$-dm, differences in pp. Means are per training run. Here $A_s$ denotes count-gated $A'\text{-dm}$ at run $s$. The 95\% intervals resample paired evaluation IDs at fixed policies. D denotes a failed manipulation check; * denotes calibration to W seed 0 only. Check columns include both gate and count audits. Count checks do not guarantee matched age, reuse or code paths, and these runs do not replicate P2--P4.}
\label{tab:spatial-p1prime-two-runs}
\begin{tabular}{rrrrrrr}
\toprule
Run & $\Delta_{\rm upd}$ & 95\% eval-ID CI & $\Delta_{\rm recv(a)}$ & $\Delta_{\rm recv(b)}$ & Check $W_0$ & Check $W_1$ \\
\midrule
0 & +11.85 & $[10.83,12.90]$ & +10.48 & +11.12 & yes & -- \\
1 & +5.15* & $[4.10,6.22]$ & +5.13* & +5.34* & yes & no \\
\bottomrule
\end{tabular}
\end{table}

\begin{figure}[htbp]
\centering
\includegraphics[width=0.74\linewidth]{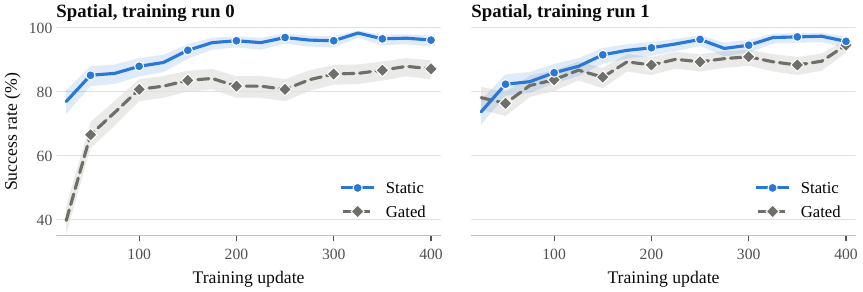}
\caption{Spatial count-control curves from both complete runs. Each point
uses 500 episodes. Markers show the eight main checkpoints and bands show 95\% Wilson intervals over episodes.
Both panels use the same truncated 35--100\% scale. Run 1 is calibrated
to $W_0$ and is not count-matched to $W_1$ within its own run. We do not select a
best checkpoint, and checkpoints are not independent training repeats.}
\label{fig:spatial-p1prime-two-runs}
\end{figure}
\begin{table}[htbp]
\centering\footnotesize\setlength{\tabcolsep}{3pt}
\begin{minipage}[t]{0.49\linewidth}\centering
\caption{Spatial success rates (\%) at all sixteen checkpoints and $W-A_s$ differences (pp). Means use updates $50,100,\ldots,400$ only.}
\paperLabel{tab:spatial-p1prime-two-runs-checkpoints}
\begin{tabular}{rrrrrrr}
\toprule
Update & $W_0$ & $A_0$ & $W_1$ & $A_1$ & $\Delta_0$ & $\Delta_1$ \\
\midrule
25 & 77.00 & 39.80 & 73.80 & 78.20 & +37.20 & -4.40 \\
50 & 85.20 & 66.60 & 82.40 & 76.40 & +18.60 & +6.00 \\
75 & 85.80 & 73.60 & 83.20 & 82.00 & +12.20 & +1.20 \\
100 & 88.00 & 80.80 & 86.00 & 83.80 & +7.20 & +2.20 \\
125 & 89.20 & 81.80 & 88.00 & 86.80 & +7.40 & +1.20 \\
150 & 93.00 & 83.60 & 91.60 & 84.60 & +9.40 & +7.00 \\
175 & 95.40 & 84.20 & 93.00 & 89.40 & +11.20 & +3.60 \\
200 & 96.00 & 81.80 & 93.80 & 88.40 & +14.20 & +5.40 \\
225 & 95.40 & 81.80 & 95.00 & 90.20 & +13.60 & +4.80 \\
250 & 97.00 & 80.80 & 96.40 & 89.40 & +16.20 & +7.00 \\
275 & 96.20 & 83.80 & 93.60 & 90.40 & +12.40 & +3.20 \\
300 & 96.00 & 85.60 & 94.60 & 91.00 & +10.40 & +3.60 \\
325 & 98.40 & 85.80 & 97.00 & 89.40 & +12.60 & +7.60 \\
350 & 96.60 & 86.80 & 97.20 & 88.40 & +9.80 & +8.80 \\
375 & 96.80 & 88.00 & 97.40 & 89.60 & +8.80 & +7.80 \\
400 & 96.20 & 87.20 & 95.80 & 94.60 & +9.00 & +1.20 \\
\bottomrule
\end{tabular}
\end{minipage}\hfill
\begin{minipage}[t]{0.49\linewidth}\centering
\caption{All ten Spatial tasks: mean success (\%) over the eight main checkpoints and $W-A_s$ differences (pp).}
\paperLabel{tab:spatial-p1prime-two-runs-tasks}
\begin{tabular}{rrrrrrr}
\toprule
Task ID & $W_0$ & $A_0$ & $W_1$ & $A_1$ & $\Delta_0$ & $\Delta_1$ \\
\midrule
0 & 95.75 & 89.50 & 95.50 & 91.25 & +6.25 & +4.25 \\
1 & 99.25 & 96.75 & 99.25 & 96.00 & +2.50 & +3.25 \\
2 & 98.50 & 92.75 & 98.50 & 96.25 & +5.75 & +2.25 \\
3 & 97.75 & 98.75 & 99.25 & 100.00 & -1.00 & -0.75 \\
4 & 92.75 & 79.25 & 90.75 & 88.75 & +13.50 & +2.00 \\
5 & 72.00 & 8.00 & 63.25 & 45.25 & +64.00 & +18.00 \\
6 & 98.50 & 97.00 & 97.75 & 96.00 & +1.50 & +1.75 \\
7 & 96.00 & 87.25 & 95.75 & 88.25 & +8.75 & +7.50 \\
8 & 90.25 & 88.25 & 90.50 & 88.00 & +2.00 & +2.50 \\
9 & 94.25 & 79.00 & 91.75 & 81.00 & +15.25 & +10.75 \\
\bottomrule
\end{tabular}
\end{minipage}
\end{table}

\section{Suite reversal and task composition}

\begin{figure}[htbp]
\centering
\includegraphics[width=0.5\linewidth]{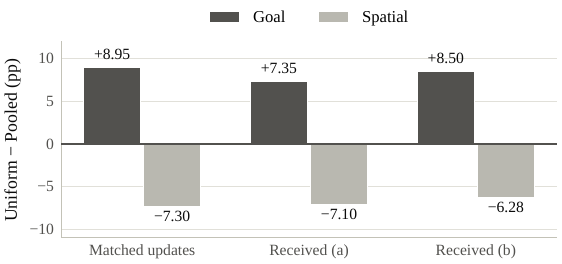}
\caption{Per-step versus pooled ratios (P2) on Goal and Spatial.
The direction reverses across suites. Budget-qualified means and
labels are in \Cref{tab:summary}.}
\label{fig:p2-cross-suite}
\end{figure}

\begin{table}[htbp]
\centering
\caption{Post-hoc task sensitivity at the eight main checkpoints.
Each task entry averages $50$ paired evaluation trials at each checkpoint
(pp); task IDs are suite-specific. Tasks are fixed members of LIBERO. Removing the largest-magnitude task is a stress test
of task composition; it is neither a decision rule nor a confidence interval.}
\label{tab:p1prime-p5-task}
\small
\begin{tabular}{rrrr}
\toprule
Task ID & Goal $W-A'\text{-dm}$ & Spatial $W-A'\text{-dm}$ & Goal $C'-C_a$ \\
\midrule
0 & +5.75 & +6.25 & -12.50 \\
1 & +0.50 & +2.50 & +0.00 \\
2 & +5.50 & +5.75 & +3.00 \\
3 & +12.25 & -1.00 & -12.75 \\
4 & +6.50 & +13.50 & +3.00 \\
5 & -0.75 & +64.00 & +2.75 \\
6 & +3.75 & +1.50 & -3.75 \\
7 & -2.50 & +8.75 & +4.00 \\
8 & +1.50 & +2.00 & +1.25 \\
9 & +12.25 & +15.25 & -18.00 \\
\midrule
All tasks & +4.48 & +11.85 & -3.30 \\
Median task & +4.63 & +6.00 & +0.63 \\
Positive tasks & 8/10 & 9/10 & 5/10 \\
Without max $|$effect$|$ task & +3.61 & +6.06 & -1.67 \\
\bottomrule
\end{tabular}
\end{table}

Three task-level patterns qualify the suite means. In Spatial P1$'$, task 5
has a large effect, but the remaining nine tasks still average $+6.06$pp.
In Goal P5, the median task effect is positive despite a negative mean.
In Goal P2, $U$ wins on only four of ten tasks despite a positive mean.
These are post-hoc observations and play no part in the decision rules.

\section{Earlier critic-loss ablation}
\label{appendix:critic-loss-ablation}

\Cref{tab:ablations}b comes from a study that predates our main setup. It used an
earlier implementation of Learned with the same credit formula and critic terms
($\alpha=0.5$, $\gamma_d=0.95$, $m=0.01$). All runs trained on LIBERO-Spatial for
500 updates from one SFT model (66.8\% initial success) on a single GPU, with 10
environments, batch size 80 and micro-batch 16. Each run disables one term:
refinement ($m=0$, which gates the hinge), the $\tau$-Bellman bootstrap
($\gamma_d=0$) or the anchor (coefficient 0). PPO-SDE differs from these runs in
more than one component and serves only as a reference. Each value averages two
500-episode evaluations of the update-499 checkpoint, so the standard errors
describe fixed policies. We report the
values as recorded in that study and did not rerun them for this paper.

\section{Recorded-batch mechanism checks}

The six batches use the first eight selected loss-call groups across four
ranks at each checkpoint (192 files in total, 912--1115 valid samples per
checkpoint). Reconstructing $c=aA+z^g+z^e$ from the recorded
inputs gives relative $\ell_2$ error below $1.2\times10^{-7}$. Each
substitute is re-normalized on the same loss-call groups, and all distances
in the following table are divided by $\|N(c)\|_2$ (not by the substitute's
norm). Centering and scaling are recomputed for each substitute, so deletion
distances are not additive.

\begin{table}[htbp]
\centering
\caption{Magnitude and remainder diagnostics on the same six $C^\prime$ batches.
Flip is the fraction of entries whose normalized credit signs differ;
$M_C$ and $M_a$ give their shares of absolute credit mass under each formula.
$d_a,d_{+g},d_{+e}$ compare normalized $C^\prime$ with analytic-only,
analytic plus baseline-gap, and analytic plus within-chain credit.
All distances divide by the norm of normalized $C^\prime$; formulas are
re-normalized per four-rank loss call. These differences are conditional on the
batch, are not additive, and do not measure clipped score gradients.}
\label{tab:credit-remainder}
\footnotesize
\setlength{\tabcolsep}{4pt}
\begin{tabular}{llrrrrrr}
\toprule
Suite & Step & Flip (\%) & $M_C$ (\%) & $M_a$ (\%) & $d_a$ & $d_{+g}$ & $d_{+e}$ \\
\midrule
Goal & 100 & 19.71 & 4.44 & 3.93 & 0.299 & 0.134 & 0.184 \\
Goal & 250 & 10.71 & 2.00 & 2.01 & 0.221 & 0.140 & 0.125 \\
Goal & 400 & 7.18 & 1.06 & 1.10 & 0.165 & 0.141 & 0.125 \\
Spatial & 100 & 6.19 & 0.78 & 0.86 & 0.141 & 0.125 & 0.092 \\
Spatial & 250 & 14.68 & 2.75 & 2.84 & 0.272 & 0.111 & 0.173 \\
Spatial & 400 & 9.12 & 1.83 & 1.91 & 0.179 & 0.111 & 0.106 \\
\bottomrule
\end{tabular}
\end{table}

The sign-changing entries carry 0.86--3.93\% of the analytic formula's
absolute credit mass and 0.78--4.44\% of the learned credit mass. Leaving
out any one loss-call group keeps fitted interior slopes within
$[0.518,0.527]$ and the terminal slope within $[0.984,1.009]$, so the fits
are stable within each batch. Log-probabilities, realized clipping and
filter weights, and score gradients were not saved, so actual PPO updates
cannot be reconstructed from these batches.

\noindent\begin{minipage}{\linewidth}
\paragraph{Frozen-head input response.}\label{appendix:frozen-tau-input}
In a separate post-hoc check, we reuse all 698 source-valid action chunks
from one frozen Goal $C'$ checkpoint-100 stochastic rollout, excluding
post-termination chunks and the bootstrap call. For saved expert features
$h_{i,f}$ and auxiliary embeddings $e_a$, we evaluate
$M_i(f,a)=\phi([h_{i,f};e_a])$, $f,a\in\{0,1,2,3\}$, on CPU in FP32.
The diagonal reproduces the saved accelerator outputs within the absolute
and relative tolerance $10^{-5}$ (maximum difference $1.1\times10^{-6}$).
For $D_i=M_i(3,3)-M_i(0,0)$, the mean of the two feature-change orders is
\[
F_i=\tfrac12\bigl[M_i(3,0)-M_i(0,0)+M_i(3,3)-M_i(0,3)\bigr],
\qquad E_i=D_i-F_i.
\]
The mean endpoint change is $0.08457$, split into feature and
auxiliary terms $0.08823$ and $-0.00366$; all 698 endpoint
changes are positive. The pooled RMS deviation from each state's
step mean is $0.03413$, versus $0.37359$ for the RMS variation of those
state means about the pooled mean. At fixed expert features, the
centered auxiliary-index response has
RMS $0.002863$. A small cross-step spread therefore does not mean that this
head ignores time, and the expert features already contain time and action
information. This check covers one duration-weighted cohort, and off-diagonal
inputs may be off-distribution. It does not measure a full-model timestep
ablation, critic calibration, parameter gradients or an effect on success rate.
\end{minipage}\par

\section{Goal and Spatial FlowNoise comparison}
\label{appendix:external-complete}

\begin{figure}[htbp]
\centering
\includegraphics[width=0.6\linewidth]{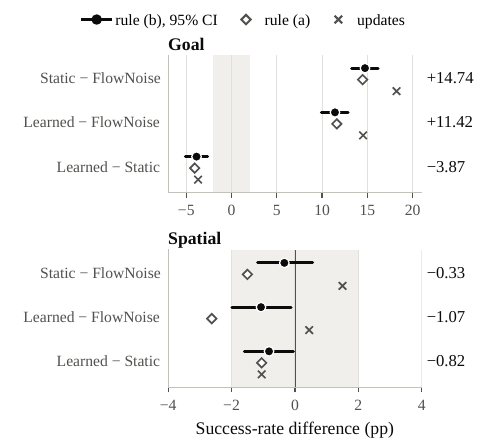}
\caption{\textbf{Static and Learned versus FlowNoise} on Goal and Spatial.
Mean paired difference under received-data rule (b), with 95\% intervals from
20,000 task-stratified evaluation-ID resamples (evaluation noise for fixed
policies). Diamonds and crosses show rule (a) and matched
updates; the shaded band marks the $\pm2$pp closeness criterion. The two
panels use different x-axis scales.}
\label{fig:external-primary}
\end{figure}

Both FN runs completed 400 outer updates, and all 16 checkpoints were
evaluated on ten tasks with 50 fixed reset IDs. We verified the training and
count logs, evaluated weights and all episode records. We reuse the existing
$W$ and $C'$ policies without retraining. In total, the two suites contribute
96 fixed policies and 48,000 episodes, of which the 32 FN policies account
for 16,000.

\begin{table}[htbp]
\centering\small
\caption{FlowNoise comparison, absolute success: mean of the eight main
checkpoints and final update 400. No checkpoint is selected.}
\label{tab:external-absolute}
\begin{tabular}{llrr}
\toprule
Suite & Method & Eight-checkpoint mean (\%) & Final 400 (\%) \\
\midrule
Goal & $W$ & 88.500 & 93.2 \\
Goal & $C'$ & 84.800 & 88.0 \\
Goal & FN & 70.275 & 78.4 \\
Spatial & $W$ & 93.500 & 96.2 \\
Spatial & $C'$ & 92.450 & 96.4 \\
Spatial & FN & 92.000 & 95.6 \\
\bottomrule
\end{tabular}

\end{table}

\begin{table}[htbp]
\centering\small\setlength{\tabcolsep}{4pt}
\caption{Goal differences in the FlowNoise comparison (pp) under rule (b) (primary), rule (a)
and matched updates, with evaluation-ID intervals.}
\label{tab:external-goal-axes}
\begin{tabular}{llrrr}
\toprule
Suite & Comparison & Received (b) & Received (a) & Updates \\
\midrule
Goal & W-FN & 14.74 [13.27, 16.19] & 14.48 [12.83, 16.13] & 18.23 [16.75, 19.68] \\
Goal & $C'$ -FN & 11.42 [9.93, 12.87] & 11.63 [10.03, 13.20] & 14.53 [13.05, 16.00] \\
Goal & $C'$ -W & -3.87 [-5.10, -2.65] & -4.08 [-5.40, -2.78] & -3.70 [-4.98, -2.43] \\
\bottomrule
\end{tabular}

\end{table}

\begin{table}[htbp]
\centering\small\setlength{\tabcolsep}{4pt}
\caption{Spatial differences in the FlowNoise comparison under the same rules.}
\label{tab:external-spatial-axes}
\begin{tabular}{llrrr}
\toprule
Suite & Comparison & Received (b) & Received (a) & Updates \\
\midrule
Spatial & W-FN & -0.33 [-1.18, 0.56] & -1.50 [-2.43, -0.53] & 1.50 [0.58, 2.48] \\
Spatial & $C'$ -FN & -1.07 [-1.99, -0.12] & -2.63 [-3.60, -1.63] & 0.45 [-0.53, 1.45] \\
Spatial & $C'$ -W & -0.82 [-1.59, -0.05] & -1.05 [-1.93, -0.18] & -1.05 [-1.93, -0.18] \\
\bottomrule
\end{tabular}

\end{table}

Each pair uses its own common received range, so $C'-W$ cannot be obtained
by subtracting the two FN comparisons. On Goal, both FN comparisons lead under
both received rules. On Spatial, all three primary readings are close, and
rule (a) is undetermined for $W-\mathrm{FN}$ and $C'-\mathrm{FN}$; no
Spatial lead is established. Goal's negative $C'-W$ readings do not change
the P4 forward label, and the reverse received-efficiency criterion is not
met. Intervals that exclude zero reflect evaluation noise.

\begin{table}[htbp]
\centering\footnotesize\setlength{\tabcolsep}{2.5pt}
\caption{All 16 checkpoint rates (\%) for each completed method in the FlowNoise
comparison. Every cell is 500 episodes.}
\label{tab:external-full16}
\begin{tabular}{llrrrrrrrrrrrrrrrr}
\toprule
Suite & Method & 25 & 50 & 75 & 100 & 125 & 150 & 175 & 200 & 225 & 250 & 275 & 300 & 325 & 350 & 375 & 400 \\
\midrule
Goal & $W$ & 68.6 & 76.4 & 79.8 & 80.6 & 87.0 & 89.4 & 87.8 & 91.2 & 92.6 & 92.2 & 90.0 & 93.2 & 91.4 & 91.8 & 93.6 & 93.2 \\
 & $C'$ & 72.0 & 75.2 & 80.8 & 83.0 & 84.0 & 86.4 & 84.8 & 84.6 & 82.6 & 84.0 & 87.4 & 88.2 & 90.6 & 89.0 & 85.0 & 88.0 \\
 & FN & 28.8 & 48.8 & 54.8 & 62.4 & 68.4 & 71.0 & 71.2 & 74.2 & 74.2 & 74.6 & 74.4 & 74.8 & 76.2 & 78.0 & 77.0 & 78.4 \\
\addlinespace[2pt]
Spatial & $W$ & 77.0 & 85.2 & 85.8 & 88.0 & 89.2 & 93.0 & 95.4 & 96.0 & 95.4 & 97.0 & 96.2 & 96.0 & 98.4 & 96.6 & 96.8 & 96.2 \\
 & $C'$ & 70.2 & 82.0 & 85.6 & 88.4 & 89.8 & 91.0 & 91.4 & 93.0 & 95.6 & 96.2 & 96.2 & 96.6 & 94.8 & 96.0 & 97.0 & 96.4 \\
 & FN & 79.4 & 83.4 & 86.2 & 90.2 & 92.2 & 92.0 & 92.4 & 94.0 & 92.8 & 93.6 & 95.0 & 92.4 & 95.0 & 94.8 & 95.6 & 95.6 \\
\bottomrule
\end{tabular}

\end{table}

\paragraph{FN training on Goal.}
Evaluation does not explain FN's Goal deficit. All three methods select ODE
steps in evaluation mode (\Cref{appendix:four-suite}), their
evaluation-environment settings match on Goal and Long, and they use the same
horizon, so the counts reflect the trained weights. Training rollouts show the
same collapse (\Cref{tab:flownoise-early}): on Goal, success falls from 0.46 at
update 1 to 0.05 at update 4, while $W$, $C'$, $A'$ and $B$ stay at 0.35 or
above.

We compared the FN baseline with the public implementation behind the reference.
The noise-network source is identical, the step formula and the
averaged joint log-likelihood match, and the noise range, entropy coefficient,
learning rates, PPO epochs, clip ratio and discounts match the reference
values for $\pi_0$ on Goal~\citep[Table~11]{chen2025pirl}. The remaining
differences are the budget and the asynchronous learner
(\Cref{tab:external-protocol}), with a behavior-corrected PPO objective in
place of the reference's serial one.

This audit does not establish that the collapse is reproducible. On Goal, FN is
the only method on the optimized path. An earlier FN attempt on the original
path, with the same seeds, algorithm and SFT model, was stopped at update 8 for
the migration, before its first checkpoint, and its training success stayed at
0.40--0.47. Two runs cannot separate run-to-run variation from the path. The
initial critic differs even under the same seeds (mean return 0.74 versus 0.93
at update 1), and the optimized path shortens actor time per update from about
650\,s to 475\,s, which changes data arrival. The path alone is not sufficient
for a collapse: FN on Spatial and Object and the Long $W$ and $C'$ runs use it
without one, and FN's proximal KL on Object reaches 0.34 without one. We have
not isolated the cause and did not run a Goal replicate, so these results
describe this FN run at this budget and not the method, and the Goal gap to FN
rests on this one run. We do not test whether it recovers under the larger
budget of~\citet{chen2025pirl}.

\begin{table}[htbp]
\centering\small\setlength{\tabcolsep}{4pt}
\caption{Training success over the first eight updates (fraction of training
episodes reaching success). The original-path FN attempts were stopped during
the implementation migration and are excluded from all other results. Goal
$W$, $C'$, $A'$ and $B$ use the original path.}
\label{tab:flownoise-early}
\begin{tabular}{llrrrrrrrr}
\toprule
Suite & Run & 1 & 2 & 3 & 4 & 5 & 6 & 7 & 8 \\
\midrule
Goal & FlowNoise, optimized path (reported run) & 0.46 & 0.40 & 0.13 & 0.05 & 0.05 & 0.10 & 0.16 & 0.14 \\
 & FlowNoise, original path (stopped) & 0.44 & 0.44 & 0.43 & 0.42 & 0.43 & 0.47 & 0.40 & 0.46 \\
 & Static & 0.40 & 0.35 & 0.37 & 0.43 & 0.43 & 0.40 & 0.44 & 0.45 \\
 & Learned & 0.39 & 0.39 & 0.45 & 0.41 & 0.42 & 0.39 & 0.42 & 0.45 \\
 & Single-step & 0.51 & 0.51 & 0.49 & 0.56 & 0.50 & 0.58 & 0.63 & 0.61 \\
 & Chain PPO & 0.41 & 0.43 & 0.42 & 0.36 & 0.46 & 0.46 & 0.41 & 0.43 \\
\midrule
Spatial & FlowNoise, optimized path (reported run) & 0.46 & 0.42 & 0.51 & 0.54 & 0.57 & 0.59 & 0.66 & 0.58 \\
 & FlowNoise, original path (stopped) & 0.47 & 0.45 & 0.47 & 0.49 & 0.43 & 0.54 & 0.43 & 0.48 \\
\midrule
Object & FlowNoise, optimized path (reported run) & 0.33 & 0.44 & 0.46 & 0.38 & 0.48 & 0.48 & 0.48 & 0.46 \\
\bottomrule
\end{tabular}

\end{table}

\section{Object and Long learning curves}
\label{appendix:object-long-snapshot}

Main-text \Cref{fig:object-long-profiles} shows all 16 Object checkpoints for each
method and every Long checkpoint. Each point is 500
evaluations of one trained policy, and the x-axis counts updates and not
received data. On Object, the Static run is historical, while Learned and
FN were trained separately. \Cref{tab:object-three-arm-snapshot} reports
means at matched updates and final points.

Object has all 16 checkpoints for each of its four methods (Static, Learned, FN and Analytic), and FN is compared at matched updates only. All three Long runs also have all 16 checkpoints. One Long
attempt was interrupted by an infrastructure failure after 17 updates,
before its first main checkpoint, and is excluded. The Long Learned run was
stopped by a host-memory guard at update 209; it continues from its update-200
checkpoint, discarding updates 201--209. The same guard stopped it again at update 265; it then continued from its update-250 checkpoint, discarding updates 251--265. No Long checkpoint reported
here uses discarded updates. The Long SFT reference
in \Cref{tab:long-initial-sft} is a separate pre-RL measurement.

Long evaluations ran on three accelerator hosts with minor hardware and software differences and the same task, trial and horizon settings: updates 25--150 on the first, $W$ at update 175 and $C'$ at update 200 on the second, and all later results plus $C'$ at update 175 on the third. We compare results across these hosts directly. The $C'$ update-200 evaluation completed all 500 episodes, but its process then exited during a log check; we accept the result after an independent audit of the 500 records, with no episode rerun.

\Cref{tab:long-received} gives the Long received counts, cut at each checkpoint as in the other suites. For $C'$ after update 200 we use the retained model lineage: 15{,}059 containers through the update-200 checkpoint plus those received by each resumed segment up to the checkpoint it resumes from (18{,}724 through update 250). This count covers the data behind the reported policy and leaves out discarded training: the interrupted segments received 663 more containers through update 209 and 1{,}132 more through update 265, a two-update qualification received 210, and other recovery attempts also consumed data that we have not tallied. It therefore understates the total data consumed by the $C'$ run after update 200.

All three Long runs are complete, and we compare them under the same rules as the other suites. Under rule (b), $W-\mathrm{FN}$ is $+18.87$pp and $C'-\mathrm{FN}$ is $+21.48$pp; rule (a) gives $+19.65$/$+22.93$pp and matched updates give $+20.90$/$+24.63$pp, with 8/8 positive differences in all six readings. $C'-W$ is $+4.00$pp under rule (b) (7/8 positive) and $+3.73$pp at matched updates (6/8), both leads under the main-text rule, and $+2.70$pp under rule (a) (6/8), which is undetermined. Reading the trailing method at the leader's budgets gives $-20.43$pp for FN against $W$, $-17.35$pp for FN against $C'$ and $-4.73$pp for $W$ against $C'$ (0/8, 0/8 and 1/8 positive). By update 400, $C'$ has received 11\% fewer containers than $W$ under the retained lineage.

\begin{table}[htbp]
\centering\small
\caption{Object success rates (\%) for Static, Learned, FlowNoise and Analytic: mean
over the eight main checkpoints (updates 50--400) and final update 400 (matched updates only).}
\label{tab:object-three-arm-snapshot}
\begin{tabular}{lrr}
\toprule
Method & Eight-checkpoint mean & Final 400 \\
\midrule
Static $W$ & 92.600 & 77.8 \\
Learned $C'$ & 96.575 & 98.2 \\
FlowNoise & 97.575 & 97.6 \\
Analytic $C_a$ & 96.100 & 95.6 \\
\bottomrule
\end{tabular}

\end{table}

\begin{table}[htbp]
\centering\small
\caption{Long checkpoint success rates (\%). Each entry is 500 trials
of one policy. All methods use the
Long SFT model; inference ran on a different accelerator type than training, and evaluation hosts differ across checkpoints (see text).}
\label{tab:long-early-snapshot}
{\setlength{\tabcolsep}{3pt}\begin{tabular}{lrrrrrrrrrrrrrrrr}
\toprule
Method & 25 & 50 & 75 & 100 & 125 & 150 & 175 & 200 & 225 & 250 & 275 & 300 & 325 & 350 & 375 & 400 \\
\midrule
Static $W$ & 50.6 & 60.4 & 67.6 & 65.6 & 64.6 & 70.0 & 68.4 & 73.2 & 74.8 & 72.4 & 71.6 & 80.6 & 79.4 & 77.4 & 76.6 & 74.6 \\
Learned $C'$ & 53.2 & 66.8 & 60.8 & 61.0 & 70.4 & 71.8 & 75.0 & 79.0 & 77.2 & 80.0 & 82.2 & 79.0 & 84.4 & 84.2 & 82.0 & 82.2 \\
FlowNoise & 49.6 & 51.2 & 57.0 & 58.6 & 64.2 & 57.6 & 60.4 & 57.6 & 62.4 & 50.8 & 56.8 & 38.8 & 57.0 & 50.8 & 56.2 & 41.6 \\
\bottomrule
\end{tabular}
}
\end{table}

\begin{table}[htbp]
\centering\small
\caption{Long per-task successes at every checkpoint (50 trials per task;
task IDs 0--9 in benchmark order).}
\label{tab:long-early-tasks}
\begin{tabular}{lrrrrrrrrrr}
\toprule
Checkpoint & 0 & 1 & 2 & 3 & 4 & 5 & 6 & 7 & 8 & 9 \\
\midrule
W25 & 4 & 44 & 41 & 44 & 27 & 29 & 23 & 16 & 6 & 19 \\
W50 & 25 & 50 & 40 & 47 & 30 & 39 & 31 & 16 & 7 & 17 \\
W75 & 27 & 50 & 48 & 49 & 32 & 46 & 29 & 17 & 13 & 27 \\
W100 & 24 & 50 & 47 & 50 & 32 & 41 & 31 & 12 & 12 & 29 \\
W125 & 26 & 48 & 46 & 45 & 34 & 44 & 35 & 21 & 7 & 17 \\
W150 & 19 & 48 & 49 & 45 & 33 & 44 & 40 & 15 & 17 & 40 \\
W175 & 24 & 50 & 49 & 43 & 34 & 45 & 36 & 22 & 22 & 17 \\
W200 & 26 & 49 & 44 & 47 & 35 & 48 & 38 & 24 & 19 & 36 \\
W225 & 30 & 48 & 49 & 43 & 33 & 48 & 40 & 28 & 21 & 34 \\
W250 & 33 & 48 & 46 & 41 & 25 & 48 & 38 & 25 & 25 & 33 \\
W275 & 28 & 47 & 41 & 42 & 29 & 45 & 34 & 28 & 24 & 40 \\
W300 & 33 & 49 & 48 & 41 & 34 & 49 & 42 & 27 & 41 & 39 \\
W325 & 32 & 49 & 49 & 46 & 25 & 49 & 41 & 33 & 31 & 42 \\
W350 & 32 & 48 & 49 & 44 & 29 & 46 & 33 & 28 & 37 & 41 \\
W375 & 32 & 49 & 44 & 44 & 28 & 46 & 37 & 28 & 30 & 45 \\
W400 & 28 & 47 & 48 & 40 & 35 & 45 & 24 & 30 & 37 & 39 \\
FN25 & 19 & 49 & 42 & 36 & 34 & 35 & 13 & 20 & 0 & 0 \\
FN50 & 15 & 49 & 45 & 49 & 20 & 43 & 24 & 11 & 0 & 0 \\
FN75 & 24 & 49 & 49 & 47 & 30 & 33 & 32 & 21 & 0 & 0 \\
FN100 & 27 & 45 & 49 & 48 & 32 & 41 & 35 & 16 & 0 & 0 \\
FN125 & 23 & 48 & 49 & 50 & 36 & 40 & 38 & 31 & 6 & 0 \\
FN150 & 23 & 49 & 42 & 49 & 27 & 42 & 32 & 24 & 0 & 0 \\
FN175 & 25 & 48 & 49 & 49 & 33 & 40 & 29 & 29 & 0 & 0 \\
FN200 & 23 & 44 & 41 & 48 & 27 & 45 & 35 & 17 & 8 & 0 \\
FN225 & 28 & 49 & 46 & 45 & 36 & 46 & 34 & 28 & 0 & 0 \\
FN250 & 18 & 30 & 31 & 49 & 27 & 47 & 31 & 21 & 0 & 0 \\
FN275 & 17 & 47 & 41 & 47 & 31 & 43 & 24 & 25 & 0 & 9 \\
FN300 & 6 & 11 & 46 & 41 & 18 & 42 & 18 & 12 & 0 & 0 \\
FN325 & 24 & 48 & 48 & 34 & 37 & 47 & 31 & 16 & 0 & 0 \\
FN350 & 16 & 21 & 47 & 42 & 27 & 44 & 27 & 29 & 0 & 1 \\
FN375 & 27 & 46 & 40 & 43 & 23 & 46 & 37 & 19 & 0 & 0 \\
FN400 & 13 & 15 & 45 & 36 & 24 & 45 & 9 & 21 & 0 & 0 \\
CP25 & 14 & 48 & 40 & 48 & 21 & 34 & 14 & 24 & 13 & 10 \\
CP50 & 22 & 50 & 40 & 48 & 29 & 37 & 34 & 24 & 21 & 29 \\
CP75 & 20 & 48 & 50 & 46 & 32 & 40 & 18 & 19 & 7 & 24 \\
CP100 & 24 & 50 & 43 & 48 & 38 & 29 & 33 & 24 & 6 & 10 \\
CP125 & 28 & 49 & 41 & 49 & 34 & 43 & 32 & 22 & 15 & 39 \\
CP150 & 25 & 50 & 48 & 46 & 40 & 39 & 44 & 20 & 15 & 32 \\
CP175 & 35 & 49 & 41 & 44 & 31 & 43 & 45 & 22 & 30 & 35 \\
CP200 & 36 & 48 & 48 & 46 & 40 & 44 & 45 & 20 & 29 & 39 \\
CP225 & 31 & 47 & 49 & 49 & 40 & 42 & 43 & 29 & 23 & 33 \\
CP250 & 33 & 49 & 49 & 49 & 31 & 42 & 39 & 32 & 36 & 40 \\
CP275 & 35 & 48 & 46 & 49 & 34 & 46 & 42 & 31 & 38 & 42 \\
CP300 & 39 & 50 & 49 & 43 & 30 & 47 & 45 & 26 & 25 & 41 \\
CP325 & 34 & 48 & 48 & 50 & 36 & 49 & 40 & 33 & 40 & 44 \\
CP350 & 34 & 49 & 49 & 48 & 40 & 47 & 45 & 30 & 38 & 41 \\
CP375 & 35 & 50 & 46 & 48 & 35 & 46 & 46 & 30 & 29 & 45 \\
CP400 & 29 & 47 & 47 & 48 & 34 & 41 & 45 & 35 & 43 & 42 \\
\bottomrule
\end{tabular}

\end{table}

\begin{table}[htbp]
\centering\small
\caption{Long cumulative received containers at each checkpoint. $C'$ follows the retained model lineage (see text).}
\label{tab:long-received}
{\setlength{\tabcolsep}{1.6pt}\footnotesize\begin{tabular}{lrrrrrrrrrrrrrrrr}
\toprule
Method & 25 & 50 & 75 & 100 & 125 & 150 & 175 & 200 & 225 & 250 & 275 & 300 & 325 & 350 & 375 & 400 \\
\midrule
Static $W$ & 1848 & 3882 & 5964 & 8068 & 10173 & 12281 & 14385 & 16488 & 18592 & 20693 & 22796 & 24893 & 26999 & 29107 & 31204 & 33302 \\
Learned $C'$ & 1982 & 3926 & 5840 & 7759 & 9608 & 11425 & 13243 & 15059 & 16937 & 18724 & 20621 & 22433 & 24230 & 26045 & 27861 & 29642 \\
FlowNoise & 1980 & 3906 & 5869 & 7822 & 9782 & 11745 & 13674 & 15584 & 17492 & 19405 & 21335 & 23268 & 25204 & 27154 & 29091 & 31028 \\
\bottomrule
\end{tabular}
}
\end{table}

\section{Static versus Learned on Object}
\label{appendix:object-pair}

This comparison uses all 16 checkpoints of the historical Static run and the
new Learned run, each evaluated on 500 fixed IDs; we re-verified Learned's
400-update logs and evaluation archives. The FN run is reported in
\Cref{tab:object-three-arm-snapshot} at matched updates only.

\begin{table}[htbp]
\centering\small
\caption{Object, Static versus Learned: mean of the eight main checkpoints
and final update 400. All checkpoint rates appear below.}
\begin{tabular}{lrr}
\toprule
Method & Eight-checkpoint mean & Final 400 \\
\midrule
Static $W$ & 92.600\% & 77.8\% \\
Learned $C'$ & 96.575\% & 98.2\% \\
\bottomrule
\end{tabular}

\end{table}

The difference $C'-W$ at matched updates is $+3.98$pp with 5/8 positive differences
at the main checkpoints, which is undetermined under our rule. Rule (a) gives
$+4.60$pp, while rule (b) gives $+1.34$pp, within the closeness band, over
the common received range of 1767--20140 containers. Since the two rules
disagree, there is no received-data lead, and the 20.4pp endpoint gap comes
from behavior late in training. The two
runs also differ in code path, data arrival and credit shape (Static's
linear schedule is not Learned's analytic coefficient), so the pair cannot
isolate the contribution of the learned remainder.

The Object Analytic run isolates it. It uses the configuration of the Object
Learned run and only replaces actor credit with the analytic part $a_\tau A$,
for 400 updates with all 16 checkpoints evaluated on the same 500 IDs.
$C'-C_a$ is $+0.48$pp at matched updates (5/8 positive, 7/8 within $\pm3$pp, close),
negative early ($-3.80$ to $-1.00$pp at updates 50--150) and positive late
($+1.40$ to $+3.00$pp at updates 250--400). Analytic stays at 95.0--97.0\% over
updates 300--400 and ends at 95.6\%, versus 77.8\% for Static. $C_a-W$ is $+3.50$pp at
matched updates (5/8 positive, undetermined), $+3.20$pp under rule (a) (6/8) and
$+0.51$pp under rule (b) (close). The two rules disagree, so Analytic's advantage over
Static lies in late-training stability. By update 400 Analytic has received 20{,}271
containers, 21.7\% fewer than Static and 0.65\% more than Learned (20{,}140). With
data matched, $C'-C_a$ stays close: $+0.75$pp under rule (b) (5/8 positive, 6/8 within
$\pm3$pp), while rule (a) gives $-2.10$pp reading $C'$ at the budgets of $C_a$ (undetermined)
and $+0.60$pp reading $C_a$ at the budgets of $C'$ (close). With the same Learned counts,
both rules give the $C'-W$ values of \Cref{tab:main-contrasts} ($+4.60$/$+1.34$pp).

\paragraph{Second Static run.}
The Static run above is historical and uses a different code path. We therefore
trained Static again with the configuration and code path of the Object Learned
run, changing only actor credit to $(\tau+1)A/K$ and the training seeds (actor 43,
environment 1); evaluation uses the same 500 IDs
(\Cref{tab:object-second-run-summary,tab:object-second-run-full16}). By update 400
it has received 20{,}970 containers, 4.1\% more than Learned and 3.4\% more than
Analytic, while the historical run received 25{,}883. The late decline reproduces:
the second run peaks at 98.8\% at update 150, falls to 87.0--91.6\% over updates
300--350 and ends at 84.8\%, averaging 87.3\% over updates 300--400 (88.8\% for the
historical run). The two Static runs are close at matched updates ($-0.17$pp, 5/8
within $\pm3$pp). Against the second run, $C'-W$ is $+4.15$pp at matched updates,
$+4.15$pp under rule (a) and $+4.31$pp under rule (b), each with 5/8 positive
differences (undetermined), and $C_a-W$ is $+3.67$pp under all three readings, a
lead for Analytic under rule (b) (7/8 positive). Both gaps come from late training:
over updates 300--400 the second run is 11.3pp below Learned and 8.5pp below
Analytic. In the update-325 evaluation, log forwarding split one episode line; we
joined it with its continuation from the same worker, and the 500 records then match
the evaluation's own summary (458/500).

\begin{table}[htbp]
\centering\small
\caption{Object runs with the second Static run: mean of the eight main
checkpoints, mean over updates 300--400, update 400, and cumulative received
containers at update 400 (500 episodes per checkpoint).}
\label{tab:object-second-run-summary}
\begin{tabular}{lrrrr}
\toprule
Method & Main mean & Updates 300--400 & Update 400 & Received at 400 \\
\midrule
Static, first run & 92.6 & 88.8 & 77.8 & 25{,}883 \\
Static, second run & 92.4 & 87.3 & 84.8 & 20{,}970 \\
Analytic & 96.1 & 95.8 & 95.6 & 20{,}271 \\
Learned & 96.6 & 98.6 & 98.2 & 20{,}140 \\
\bottomrule
\end{tabular}

\end{table}

\begin{table}[htbp]
\centering\footnotesize\setlength{\tabcolsep}{2.5pt}
\caption{All 16 Object checkpoint rates (\%) for both Static runs, Analytic and
Learned (500 episodes each).}
\label{tab:object-second-run-full16}
\begin{tabular}{lrrrrrrrrrrrrrrrr}
\toprule
Method & 25 & 50 & 75 & 100 & 125 & 150 & 175 & 200 & 225 & 250 & 275 & 300 & 325 & 350 & 375 & 400 \\
\midrule
Static, first run & 82.2 & 92.8 & 95.4 & 97.0 & 98.2 & 97.0 & 98.8 & 97.8 & 95.4 & 95.8 & 97.8 & 90.6 & 89.2 & 92.0 & 94.4 & 77.8 \\
Static, second run & 77.4 & 94.0 & 96.8 & 97.2 & 96.4 & 98.8 & 97.6 & 97.6 & 93.2 & 90.4 & 93.0 & 87.0 & 91.6 & 89.6 & 83.4 & 84.8 \\
Analytic & 76.2 & 93.6 & 93.2 & 95.6 & 98.0 & 98.0 & 98.6 & 97.8 & 96.8 & 95.4 & 97.4 & 97.0 & 95.4 & 95.8 & 95.0 & 95.6 \\
Learned & 71.2 & 91.8 & 91.6 & 91.8 & 95.4 & 97.0 & 99.0 & 98.2 & 98.2 & 98.4 & 99.6 & 98.4 & 98.4 & 98.8 & 99.0 & 98.2 \\
\bottomrule
\end{tabular}

\end{table}

\section{Per-task results}
\label{appendix:external-tasks}

\Cref{tab:per-task-mean,tab:per-task-final} report success on every task for
the completed runs that have task-level records. Task IDs follow the benchmark
order in \Cref{tab:task-names}. Long per-task counts are in
\Cref{tab:long-early-tasks}.

\begin{table}[htbp]
\centering\small\setlength{\tabcolsep}{4pt}
\caption{Per-task success (\%): mean over the eight main checkpoints. Each
cell averages eight policies with 50 episodes each. Averaging across a row
gives the suite mean in \Cref{tab:main-absolute} or \Cref{tab:ablations}.}
\label{tab:per-task-mean}
\begin{tabular}{llrrrrrrrrrr}
\toprule
Suite & Method & 0 & 1 & 2 & 3 & 4 & 5 & 6 & 7 & 8 & 9 \\
\midrule
Goal & Static & 77.8 & 98.5 & 89.0 & 85.8 & 83.5 & 96.8 & 89.0 & 97.0 & 99.5 & 68.3 \\
 & Learned & 64.8 & 99.0 & 88.8 & 74.8 & 85.0 & 99.3 & 84.0 & 99.3 & 99.8 & 53.5 \\
 & FlowNoise & 11.8 & 98.0 & 79.5 & 71.5 & 89.5 & 82.5 & 83.0 & 89.3 & 97.8 & 0.0 \\
 & Single-step & 74.5 & 98.0 & 79.5 & 80.0 & 75.8 & 94.3 & 77.3 & 98.0 & 97.0 & 46.8 \\
 & Chain PPO & 83.0 & 97.8 & 86.3 & 80.3 & 84.8 & 97.8 & 85.3 & 98.8 & 98.8 & 50.3 \\
\midrule
Spatial & Static & 95.8 & 99.3 & 98.5 & 97.8 & 92.8 & 72.0 & 98.5 & 96.0 & 90.3 & 94.3 \\
 & Learned & 95.3 & 99.0 & 99.5 & 99.3 & 88.3 & 66.5 & 98.0 & 95.0 & 91.0 & 92.8 \\
 & FlowNoise & 90.0 & 95.0 & 98.3 & 98.5 & 94.0 & 70.0 & 97.8 & 95.3 & 88.8 & 92.5 \\
\midrule
Object & Static & 88.3 & 90.0 & 97.8 & 97.8 & 99.5 & 83.5 & 95.8 & 81.8 & 97.5 & 94.3 \\
 & Learned & 98.0 & 99.5 & 98.0 & 97.5 & 99.8 & 90.3 & 95.8 & 89.3 & 100.0 & 97.8 \\
 & FlowNoise & 98.5 & 99.5 & 97.5 & 99.0 & 100.0 & 89.8 & 98.0 & 95.8 & 100.0 & 97.8 \\
\bottomrule
\end{tabular}

\end{table}

\begin{table}[htbp]
\centering\small\setlength{\tabcolsep}{4pt}
\caption{Per-task success (\%) at update 400 (50 episodes per task).}
\label{tab:per-task-final}
\begin{tabular}{llrrrrrrrrrr}
\toprule
Suite & Method & 0 & 1 & 2 & 3 & 4 & 5 & 6 & 7 & 8 & 9 \\
\midrule
Goal & Static & 96 & 100 & 92 & 86 & 86 & 100 & 92 & 100 & 100 & 80 \\
 & Learned & 80 & 100 & 98 & 84 & 86 & 100 & 86 & 100 & 100 & 46 \\
 & FlowNoise & 48 & 100 & 86 & 84 & 86 & 96 & 90 & 94 & 100 & 0 \\
 & Single-step & 82 & 98 & 96 & 90 & 82 & 98 & 88 & 100 & 96 & 38 \\
 & Chain PPO & 88 & 100 & 92 & 76 & 88 & 98 & 90 & 98 & 100 & 78 \\
\midrule
Spatial & Static & 94 & 100 & 100 & 100 & 88 & 96 & 100 & 98 & 92 & 94 \\
 & Learned & 100 & 98 & 100 & 100 & 86 & 94 & 100 & 96 & 92 & 98 \\
 & FlowNoise & 94 & 92 & 100 & 98 & 96 & 98 & 98 & 96 & 90 & 94 \\
\midrule
Object & Static & 76 & 46 & 98 & 100 & 100 & 70 & 74 & 46 & 82 & 86 \\
 & Learned & 100 & 100 & 98 & 100 & 98 & 90 & 98 & 98 & 100 & 100 \\
 & FlowNoise & 100 & 100 & 98 & 96 & 100 & 92 & 98 & 94 & 100 & 98 \\
\bottomrule
\end{tabular}

\end{table}

\begin{table}[htbp]
\centering\footnotesize
\caption{Task names by benchmark ID.}
\label{tab:task-names}
\begin{tabular}{rp{0.44\linewidth}p{0.44\linewidth}}
\toprule
ID & Goal & Long \\
\midrule
0 & open the middle drawer of the cabinet & put both the alphabet soup and the tomato sauce in the basket \\
1 & put the bowl on the stove & put both the cream cheese box and the butter in the basket \\
2 & put the wine bottle on top of the cabinet & turn on the stove and put the moka pot on it \\
3 & open the top drawer and put the bowl inside & put the black bowl in the bottom drawer of the cabinet and close it \\
4 & put the bowl on top of the cabinet & put the white mug on the left plate and put the yellow and white mug on the right plate \\
5 & push the plate to the front of the stove & pick up the book and place it in the back compartment of the caddy \\
6 & put the cream cheese in the bowl & put the white mug on the plate and put the chocolate pudding to the right of the plate \\
7 & turn on the stove & put both the alphabet soup and the cream cheese box in the basket \\
8 & put the bowl on the plate & put both moka pots on the stove \\
9 & put the wine bottle on the rack & put the yellow and white mug in the microwave and close it \\
\midrule
ID & Spatial & Object \\
\midrule
0 & pick up the black bowl between the plate and the ramekin and place it on the plate & pick up the alphabet soup and place it in the basket \\
1 & pick up the black bowl next to the ramekin and place it on the plate & pick up the cream cheese and place it in the basket \\
2 & pick up the black bowl from table center and place it on the plate & pick up the salad dressing and place it in the basket \\
3 & pick up the black bowl on the cookie box and place it on the plate & pick up the bbq sauce and place it in the basket \\
4 & pick up the black bowl in the top drawer of the wooden cabinet and place it on the plate & pick up the ketchup and place it in the basket \\
5 & pick up the black bowl on the ramekin and place it on the plate & pick up the tomato sauce and place it in the basket \\
6 & pick up the black bowl next to the cookie box and place it on the plate & pick up the butter and place it in the basket \\
7 & pick up the black bowl on the stove and place it on the plate & pick up the milk and place it in the basket \\
8 & pick up the black bowl next to the plate and place it on the plate & pick up the chocolate pudding and place it in the basket \\
9 & pick up the black bowl on the wooden cabinet and place it on the plate & pick up the orange juice and place it in the basket \\
\bottomrule
\end{tabular}

\end{table}

\paragraph{Task heterogeneity in the FlowNoise comparison.}
Breaking the complete Goal and Spatial curves down by task shows that suite
averages need not describe a typical task. Under the predefined pair-specific
received-data interpolation, $W-\mathrm{FN}$ and $C'-\mathrm{FN}$ have positive
point differences on eight and seven of ten Goal tasks, respectively, with the
largest gains on tasks 0 and 9. Re-averaging the same fixed policies after
omitting each task in turn gives ranges $[9.57,17.35]$pp and $[6.38,13.30]$pp.
We use this only as a descriptive sensitivity check.

On Spatial, both comparisons have positive point differences on seven tasks even
though the suite means are $-0.33$pp and $-1.07$pp. On task 5 the differences are
$-14.50$pp and $-17.73$pp, and $C'-\mathrm{FN}$ also has $-6.65$pp on task 4.
Omitting task 5 changes the remaining-task means to $+1.24$pp and $+0.78$pp, so
closeness in the aggregate can come from cancellation between tasks. All tasks
stay in the main results, and these point differences are not significance tests,
evidence of equivalence or predictions for unseen tasks. Task IDs are
suite-specific, and because budget ranges are pair-specific, one contrast cannot
be derived by subtracting the other two.

\begin{figure}[htbp]
\centering
\includegraphics[width=0.8\linewidth]{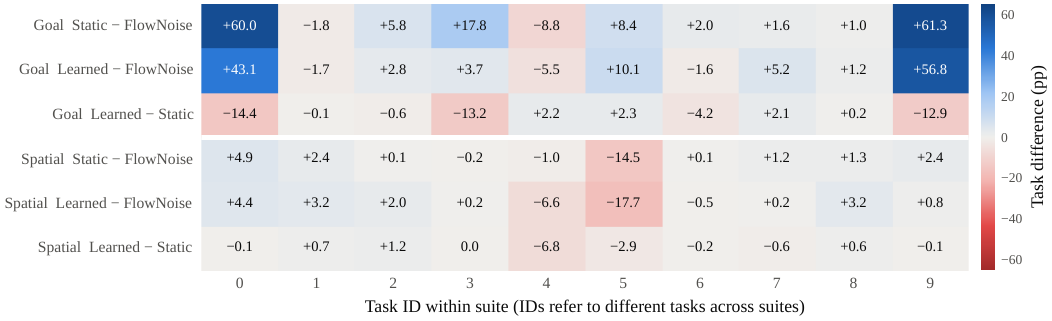}
\caption{Task decomposition of the three predefined comparisons in the FlowNoise
comparison on Goal and Spatial. Each cell averages the task's point differences
over the eight pair-specific received-data points, using all fifty evaluation
IDs. Blue favors the left method. The policies and budgets are the same as in
the suite-level results, with no additional episodes or training runs, and all
tasks remain in the main analysis.}
\label{fig:external-task-heterogeneity}
\end{figure}

\paragraph{Tasks with no FN successes.}
\Cref{tab:flownoise-task-loss} tracks the tasks behind the Goal gap and the
two Long tasks where FN has no successes. On Goal at update 25,
FlowNoise scores 144/500, against 343/500 for $W$ and 360/500 for $C'$, and
at most 5/50 on tasks 0, 5, 6, 7 and 9. Most tasks recover; task 9 does not
within 400 updates.

Tasks 0 and 9 account for 82\% of $W-\mathrm{FN}$ and 87\% of $C'-\mathrm{FN}$
under rule (b). Without them, $W-\mathrm{FN}$ and $C'-\mathrm{FN}$ shrink from
$+14.74$/$+11.42$pp to $+3.26$/$+1.79$pp under rule (b), the latter within the
$\pm2$pp closeness band; from $+14.48$/$+11.63$pp to $+3.16$/$+3.00$pp under
rule (a); and from $+18.23$/$+14.53$pp to $+6.00$/$+4.84$pp at matched updates.
At matched updates, the means of $W$/$C'$/FN are 88.50/84.80/70.28\% on all
tasks and 92.38/91.22/86.38\% without tasks 0 and 9. This omission is a post-hoc
description; all tasks remain in the main results.

Tasks 0 and 9 are also the weakest early Goal tasks for $B$ (8/50 each at
update 25), so they appear fragile at this budget, but $W$, $C'$, $A'$ and $B$
never reach 0/50 on any Goal task. On Object, FN's lowest task count at any
checkpoint is 22/50. On Spatial, task 5 starts near zero for every method
($W$/$C'$/FN at 2/0/0 of 50 at update 25), and FN recovers it first. On Long, FN
scores 0/50 on task 9 at 14 of 16 checkpoints (9/50 at update 275 and 1/50 at
update 350) and on task 8 at 14 of 16 (6/50 at update 125 and 8/50 at update 200), whereas the initial model scores 4/50 on each;
on the other eight tasks at update 100 it scores 293 of 400, against 287 for $W$
and 289 for $C'$.

\begin{table}[htbp]
\centering\small\setlength{\tabcolsep}{4pt}
\caption{Successes out of 50 on the tasks dropped by the FN run, one policy per
cell. The initial Long SFT model
scores 4/50 on each of Long tasks 8 and 9 (\Cref{tab:long-initial-sft}).}
\label{tab:flownoise-task-loss}
\begin{tabular}{llrrrrrrrrrrr}
\toprule
Task & Method & 25 & 50 & 75 & 100 & 125 & 150 & 200 & 250 & 300 & 350 & 400 \\
\midrule
Goal 0 & Static & 30 & 18 & 27 & 33 & 38 & 39 & 41 & 45 & 40 & 47 & 48 \\
 & Learned & 25 & 20 & 29 & 27 & 25 & 25 & 31 & 37 & 41 & 38 & 40 \\
 & FlowNoise & 0 & 0 & 0 & 0 & 0 & 0 & 0 & 2 & 3 & 18 & 24 \\
\midrule
Goal 5 & Static & 47 & 49 & 50 & 47 & 50 & 50 & 49 & 48 & 48 & 46 & 50 \\
 & Learned & 45 & 48 & 50 & 50 & 50 & 50 & 49 & 50 & 50 & 50 & 50 \\
 & FlowNoise & 0 & 0 & 5 & 37 & 49 & 48 & 50 & 50 & 48 & 49 & 48 \\
\midrule
Goal 9 & Static & 14 & 24 & 20 & 20 & 33 & 32 & 36 & 37 & 43 & 41 & 40 \\
 & Learned & 18 & 23 & 28 & 24 & 33 & 38 & 18 & 30 & 23 & 35 & 23 \\
 & FlowNoise & 0 & 0 & 0 & 0 & 0 & 0 & 0 & 0 & 0 & 0 & 0 \\
\midrule
Long 8 & Static & 6 & 7 & 13 & 12 & 7 & 17 & 19 & 25 & 41 & 37 & 37 \\
 & Learned & 13 & 21 & 7 & 6 & 15 & 15 & 29 & 36 & 25 & 38 & 43 \\
 & FlowNoise & 0 & 0 & 0 & 0 & 6 & 0 & 8 & 0 & 0 & 0 & 0 \\
\midrule
Long 9 & Static & 19 & 17 & 27 & 29 & 17 & 40 & 36 & 33 & 39 & 41 & 39 \\
 & Learned & 10 & 29 & 24 & 10 & 39 & 32 & 39 & 40 & 41 & 41 & 42 \\
 & FlowNoise & 0 & 0 & 0 & 0 & 0 & 0 & 0 & 0 & 0 & 1 & 0 \\
\bottomrule
\end{tabular}

\end{table}

\begin{table}[htbp]
\centering\small
\caption{Task sensitivity at the pair-specific received budgets (rule b). Positive
task counts refer to point differences and do not imply significance.
Leave-one-task-out ranges re-average the remaining nine tasks.}
\label{tab:external-task-sensitivity}
\begin{tabular}{llrrr}
\toprule
Suite & Comparison & Mean (pp) & Positive tasks & Omit-one range (pp) \\
\midrule
Goal & $W-\mathrm{FN}$ & +14.74 & 8/10 & +9.57 to +17.35 \\
Goal & $C'-\mathrm{FN}$ & +11.42 & 7/10 & +6.38 to +13.30 \\
Goal & $C'-W$ & -3.87 & 4/10 & -4.55 to -2.70 \\
Spatial & $W-\mathrm{FN}$ & -0.33 & 7/10 & -0.91 to +1.24 \\
Spatial & $C'-\mathrm{FN}$ & -1.07 & 7/10 & -1.68 to +0.78 \\
Spatial & $C'-W$ & -0.82 & 3/10 & -1.05 to -0.15 \\
\bottomrule
\end{tabular}

\end{table}

\section{RoboCasa early-training observation}
\label{appendix:robocasa}

\paragraph{Setup.}
On RoboCasa~\citep{nasiriany2024robocasa} \textsc{CloseDrawer}, we compare
one historical Learned DAPC run with one single-step PPO run, both from a
separate $\pi_0$ SFT model with $K=4$. The runs use 64 environments,
300-step episodes and one rollout epoch per iteration on eight
accelerators, and their configuration differs from the LIBERO
implementation. Median iteration times were 332s and 330s, and total time
over 300 iterations differed by 2\%, as both runs were rollout-bound.
Received-trajectory counts were not recovered, so iterations serve only as
a nominal budget. Learned froze its actor for the first 15 iterations, so
its iteration-49 checkpoint reflects 34 actor-update iterations. We have no Static
run for this task, since we prioritized the LIBERO comparison.

\paragraph{Results.}
In the 32-episode in-loop evaluations, Learned first reaches 78.1\% at
iteration 49 and PPO at iteration 99. These readings are coarse: SFT
re-evaluations range from 59.4\% to 71.9\%, and the PPO@99 checkpoint was not
retained. We therefore re-evaluated the retained Learned@49 and PPO@161
policies on 512 episodes (\Cref{tab:robocasa}): 377/512 versus 336/512,
$+8.0078$pp. This re-evaluation does not correct for which checkpoints were
retained or for the earlier expansion from 128 to 512 episodes. We read it
as evidence of faster early progress per iteration and do not quantify a
sample-efficiency gain from it. After their peaks, both in-loop curves degrade,
Learned more strongly (9.4\% versus 37.5\% at iteration 299).

\begin{table}[htbp]
\centering\small\setlength{\tabcolsep}{3pt}
\caption{RoboCasa \textsc{CloseDrawer}: retained policies. Iterations are not matched received-data budgets.}
\label{tab:robocasa}
\begin{tabular}{lrrr}
\toprule
Method & Iteration & Successes & SR (\%) \\
\midrule
Learned & 49 & 377/512 & 73.6 \\
Single-step & 161 & 336/512 & 65.6 \\
\bottomrule
\end{tabular}

\end{table}

\begin{figure}[htbp]
\centering
\includegraphics[width=0.78\linewidth]{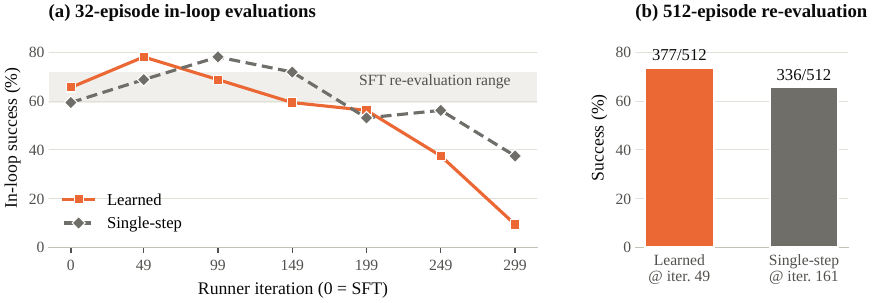}
\caption{RoboCasa \textsc{CloseDrawer}. (a)~All 32-episode in-loop
evaluations over 300 iterations, including late degradation; iteration 0 is
the SFT model and the shaded band is the range of SFT re-evaluations.
(b)~512-episode re-evaluation of the retained policies at different
iterations. The two panels are separate measurements.}
\label{fig:robocasa-retained}
\end{figure}

\paragraph{Evaluation protocol.}
Both retained-policy evaluations use 32 environment slots, seeds 100--131,
one uncounted warmup round and 16 counted reset rounds, giving 512 episodes
of length 300 per method with action chunk 5. Seeds and reset order match, but
full initial-state hashes were not recorded, and robot joint initialization
uses a separate RNG path, so simulator states may not be bit-identical. We
report success counts and point differences without significance tests.

\end{document}